\documentclass[11pt,a4paper]{article}
\usepackage[T1]{fontenc}
\usepackage[utf8]{inputenc}
\usepackage{lmodern,xcolor}
\usepackage{amsmath,amssymb,amsthm,mathtools}
\usepackage{comment}
\usepackage[margin=2.5cm]{geometry}
\usepackage[numbers,sort&compress]{natbib}
\usepackage[colorlinks=true,linkcolor=blue,citecolor=blue,urlcolor=blue]{hyperref}
\usepackage{microtype}
\usepackage{csquotes}
\newcommand{\doi}[1]{\href{https://doi.org/#1}{\nolinkurl{doi:#1}}}

\allowdisplaybreaks
\newcommand{\E}{\mathbb E}

\newcommand{\R}{\mathbb R}
\newcommand{\Qcal}{\mathcal Q}

\newtheorem{thm}{Theorem}[section]
\newtheorem{prop}[thm]{Proposition}
\newtheorem{lemma}[thm]{Lemma}
\newtheorem{cor}[thm]{Corollary}
\theoremstyle{definition}

\theoremstyle{remark}
\newtheorem{remark}[thm]{Remark}
\numberwithin{equation}{section}

\title{Free energy of single-layer neural networks:\protect\\
General bounds beyond convexity and an exact Gaussian-mixture formula}

\author{Francesco Camilli\thanks{Corresponding author.
\href{mailto:francesco.camilli2@unibo.it}{\texttt{francesco.camilli2@unibo.it}}}, Pierluigi Contucci, Federica Gerace, Emanuele Mingione\\[2pt]
\small Department of Mathematics, Alma Mater Studiorum--Universit\`a di Bologna\\
\small Piazza di Porta San Donato 5, 40126 Bologna, Italy}

\hypersetup{pdfauthor={Francesco Camilli, Pierluigi Contucci, Federica Gerace, Emanuele Mingione}}
\date{}
\begin{document}
\maketitle

\begin{abstract}
We derive variational upper bounds on the free entropy of single-layer neural networks trained on Gaussian inputs, as the number of examples and weights grow in fixed proportion. The bounds cover bounded Lipschitz losses, including nonconvex losses, and hold uniformly over all deterministic weight priors supported on a sphere. By dividing weight space into thin shells, we extend the bounds to product priors and remove the radius cutoff under a tail condition. For Gaussian-mixture classification with convex losses and confined log-concave product priors, the new upper bound matches the lower bound from our August 2026 preprint. This gives an exact formula for the limiting free energy and yields training and test errors under the stated assumptions on the variational optimizers.
\end{abstract}

\section{Introduction}
\label{sec:introduction}

We study single-layer neural networks with one scalar output, where the score of an input is its normalized inner product with the weight vector. In the Gibbs model, weights with smaller training loss receive more mass relative to a chosen prior. As the dimension and the number of training examples grow at a fixed ratio, we study the expected logarithm of the Gibbs normalizing constant per weight. We call this quantity the pressure. In this paper, free energy refers to the same quantity.

Our main result is a variational upper bound for independent Gaussian inputs and bounded Lipschitz losses, including nonconvex losses. The bound is uniform over all deterministic weight priors supported on a fixed sphere. These include discrete priors, weighted surface measures, and priors with dependent coordinates. The choice of prior enters through a simpler model in a Gaussian field, while the error in the bound is independent of that choice. The same error bounds apply after conditioning the prior on a thin shell and projecting that shell onto a sphere. Using this construction, we obtain an upper bound for product priors on bounded sets and, under a quadratic exponential moment condition, on the full weight space.

The scalar version of the bound gives an exact result for classification on Gaussian-mixture data. In our August 2026 preprint~\cite{CCGM26}, we obtained variational upper and lower bounds for convex losses and quadratically confined log-concave product priors. The two bounds differed in the order of the outer optimizations. Here we localize both the norm of the weights and their alignment with the mixture signal. We apply the spherical bound to bounded truncations of the utility under the resulting conditional priors. After removing the cutoffs, the upper bound matches the earlier lower bound extended to the full overlap interval at each radius. The resulting pressure formula also yields training and test errors under the perturbation and parameter-selection hypotheses stated below.

\subsection{Related work}
\label{sec:related-work}

Rosenblatt and Cover studied single-layer classifiers and their separating capacity~\cite{Rosenblatt58,Cover65}. Statistical-mechanics work addressed the geometry of the weights and learning from examples~\cite{Gardner88,GardnerDerrida88,Mezard1989Cavity,SeungSompolinskyTishby92}. The spherical model with negative margin is a canonical example in which replica symmetry breaking arises~\cite{FranzParisi16}. Rigorous analyses of pressure and overlaps include~\cite{ShcherbinaTirozzi2003,Talagrand2002GaussianPerceptron,Tala_vol1}. Recent works give exact free-energy formulas for the standard uniform spherical and Ising priors~\cite{OpenAISphere26,OpenAIIsing26,FuSohn26}. \cite{ChenMourratPerceptron26} identifies the free energy for a class of models that admit a bipartite spin-glass representation.

Adaptive interpolation has given exact formulas for generalized linear models and optimal errors in Bayes-optimal inference~\cite{JeanGLM_PNAS}. Related work on mismatched inference and effective generalized linear descriptions of neural networks includes~\cite{CamilliContucciMingioneSciPost22,CamilliContucciMingione2024,camilli-tiepova-barbier2023fundamental,CamilliTieplovaBergaminBarbierCOLT25}. Gaussian comparison methods give precise high-dimensional asymptotics for convex regularized estimators and for classification of Gaussian mixtures~\cite{ThrampoulidisAbbasiHassibi18,Aubin2020Perceptron,mignacco20a_GMM_Gordon,Loureiro2021GMM,GerbelotAbbaraKrzakala2023,montanari2019generalization}. Our Gaussian-mixture result concerns the finite-temperature Gibbs measure and uses the overlap concentration from log-concavity in~\cite{CCGM26}. When the selected norm and alignment converge to their ground-state values as in~\cite{CCGM26}, the zero-temperature limit of~\eqref{eq:learning-classification} recovers the Gaussian-tail test-error formula for ridge-regularized classifiers in the balanced, zero-intercept case of~\cite[Theorem~2]{mignacco20a_GMM_Gordon}, after matching the noise normalization. Related concentration results appear in~\cite{BarbierPanchenkoSaenz2022,Barbier_regression}. The Gaussian-prior specialization is treated directly in the Shcherbina--Tirozzi companion~\cite{CCMST26}.

\paragraph{AI use statement.}
The strategy and the scientific ideas are the authors' own. ChatGPT (OpenAI) and Claude (Anthropic) were used to revise and reorganize parts of the text and to review the arguments adversarially, which led to some improvements in the technical lemmas. The authors verified all arguments and take full responsibility for the content.

\section{Main results}
\label{sec:main}

We first give the upper bounds for weights on a sphere and extend them to product priors. For Gaussian-mixture classification, we then give the exact free energy, the resulting training loss and test error, and the extension to independent external fields.

\subsection{Upper bounds for arbitrary spherical priors}
\label{sec:main-sphere}

A single-layer network with weight vector $\sigma\in\R^N$ acts on an input $g\in\R^N$ through the scalar product
\begin{align*}
 \frac{g\cdot\sigma}{\sqrt N}.
\end{align*}
The training loss evaluates this quantity on each example. We denote the loss on a single example by $-u$ and call $u$ the utility; a convex loss is a concave utility. The inverse temperature is included in $u$.

The prior on the weights is supported on a sphere. Fix $\rho>0$ and let $\pi_N$ be any deterministic probability measure supported on
\begin{align*}
 \Sigma_{N,\rho}
 =\left\{\sigma\in\R^N:\|\sigma\|^2=N\rho\right\}.
\end{align*}
The training set consists of $\lfloor\alpha N\rfloor$ independent standard Gaussian inputs $g_\mu$, where $\alpha>0$ is the limiting ratio between the number of examples and the number of weights. Define the pressure
\begin{align}
 p_N^\pi(u)
 =\frac1N\E\log\int
 \exp\left\{
   \sum_{\mu=1}^{\lfloor\alpha N\rfloor}
   u\left(\frac{g_\mu\cdot\sigma}{\sqrt N}\right)
 \right\}\pi_N(d\sigma).
\end{align}
Label-dependent losses with labels independent of the Gaussian inputs are covered in Appendix~\ref{app:poissonization}.

In the proofs we follow the usage of statistical physics: the weights are also called spins, the inputs patterns, and the normalized scalar product of two weight vectors is their overlap.
The variational bounds use nondecreasing profiles with one entry per level of a hierarchy. Fix $r\ge2$. Let $(\nu_\gamma)$ be the random probability weights of a Ruelle probability cascade with mass parameters $j/r$, for $1\le j<r$. Write $L(\gamma,\gamma')$ for the level of common ancestry, numbered from $1$ to $r$. After averaging over the cascade, the level of two independent samples from its weights is uniform on these $r$ values. Appendix~\ref{sec:shared-contacts} recalls the construction of the associated Gaussian fields.

The scalar trial profiles belong to $\mathcal K_M$ and $\mathcal K_\rho$, with the domains and pairing defined by
\begin{align}
 \mathcal K_M
 &=\left\{
    p\in\R^r:0\le p_1\le\cdots\le p_r\le M
   \right\},\qquad
 \langle p,q\rangle_r=\frac1r\sum_{\ell=1}^r p_\ell q_\ell.
\end{align}
Constant profiles give the scalar comparison. Appendix~\ref{sec:path-completion} explains the passage from finite profiles to bounded nondecreasing paths.

Let the Gaussian comparison fields be independent of the cascade weights and have covariances
\begin{align}
 \E z_{i,\gamma}(p)z_{j,\gamma'}(p)
 &=\delta_{ij}p_{L(\gamma,\gamma')},\\
 \E z_\gamma(q)z_{\gamma'}(q)
 &=q_{L(\gamma,\gamma')}.
\end{align}
Define the one-body pressure and the single-pattern functional by
\begin{align}
 \Gamma^\pi_{N,r}(p)
 &=\frac1N\E\log\sum_\gamma\nu_\gamma
   \int\exp\left\{
      \sum_{i=1}^N z_{i,\gamma}(p)\sigma_i
   \right\}\pi_N(d\sigma)
   -\frac12\rho p_r,\\
 \Psi_{\rho,r}^u(q)
 &=\E\log\sum_\gamma\nu_\gamma\,
   \E_Z\exp\left\{
      u\left(z_\gamma(q)+\sqrt{\rho-q_r}\,Z\right)
   \right\}.
\end{align}
Here $Z$ is a standard Gaussian independent of the cascade and its fields. Its expectation is taken inside the logarithm. It accounts for the variance between the largest trial overlap and the prescribed self-overlap.

For constant profiles, the corresponding scalar functionals are
\begin{align}
 \Gamma^\pi_{N,1}(p)
 &=\frac1N\E_z\log\int
   e^{\sqrt p\,z\cdot\sigma}\pi_N(d\sigma)
   -\frac12p\rho,\\
 \Psi_{\rho,1}^u(q)
 &=\E_v\log\E_Z
   e^{u(\sqrt q\,v+\sqrt{\rho-q}\,Z)},
 \qquad 0\le q\le\rho.
\end{align}
In these expressions, $z$ is a standard Gaussian vector and $v,Z$ are independent standard Gaussian variables.

\begin{thm}[Upper bounds for arbitrary spherical priors]
\label{thm:main-pc}
Suppose that $u$ is bounded and globally $L_u$-Lipschitz. No concavity is required. For every fixed $r\ge2$ and $M>\alpha L_u^2$,
\begin{align}
 \limsup_{N\to\infty}
 \left[
 p_N^\pi(u)
 -\inf_{q\in\mathcal K_\rho}
  \sup_{p\in\mathcal K_M}
  \left\{
   \Gamma^\pi_{N,r}(p)
   +\frac12\langle p,q\rangle_r
   +\alpha\Psi_{\rho,r}^u(q)
  \right\}
 \right]
 &\le\frac{C_{u,\alpha,\rho}}{\sqrt r}.
 \label{eq:main-pc-hopf}
\end{align}
For every finite $M>0$, a second bound is
\begin{align}
 \limsup_{N\to\infty}
 \left[
 p_N^\pi(u)
 -\inf_{p\in\mathcal K_M}
  \sup_{q\in\mathcal K_\rho}
  \left\{
   \Gamma^\pi_{N,r}(p)
   +\frac12\langle p,q\rangle_r
   +\alpha\Psi_{\rho,r}^u(q)
  \right\}
 \right]
 &\le\frac{C_{u,\alpha,\rho}}{\sqrt r}.
 \label{eq:main-pc-fixed}
\end{align}
The scalar comparison gives, for every finite $M>0$,
\begin{align}
 \limsup_{N\to\infty}
 \left[
 p_N^\pi(u)
 -\inf_{0\le p\le M}
  \left\{
   \Gamma^\pi_{N,1}(p)
   +\sup_{0\le q\le\rho}
    \left[
      \frac12pq+\alpha\Psi_{\rho,1}^u(q)
    \right]
  \right\}
 \right]
 &\le0.
 \label{eq:main-rs-upper}
\end{align}
All three bounds are uniform over the choice of the deterministic reference measure on the sphere. The constants and the vanishing finite-size errors are independent of that measure.
\end{thm}

The first two bounds follow from different choices of the comparison fields and are proved separately. The third uses constant covariance profiles.

\begin{remark}[Uniformity in the spherical measure]
\label{rem:spherical-uniformity}
In each of the three inequalities, one may take the supremum over the reference measures inside the limit superior, using the corresponding one-body pressure for each measure. The bounds can therefore be applied conditionally on auxiliary randomness independent of the patterns. This is useful for the radius and alignment constraints introduced below.
\end{remark}

The class of reference measures includes discrete measures and arbitrary tilts of normalized spherical surface measure. For example,
\begin{align}
\pi_N(d\sigma)
&=\frac{w_N(\sigma)\omega_{N,\rho}(d\sigma)}
         {\int w_N\,d\omega_{N,\rho}},\quad
 w_N\ge0,\quad
 0<\int w_N\,d\omega_{N,\rho}<\infty.
\end{align}
No factorization, log-concavity, or symmetry of the weight is required. The dependence on the reference measure is retained in the one-body pressure. Keeping this finite-size quantity in the bound also covers sequences of measures for which its limit is not known. The standard uniform spherical and Ising measures are treated in~\cite{OpenAISphere26,OpenAIIsing26,FuSohn26}.

\subsection{Removing the fixed-radius constraint}

Let $\mu$ be a probability measure on $\mathbb R$ and put $M_N=\lfloor\alpha N\rfloor$. Define
\begin{align}
 p_N^{\mu,K}(u)
 &:=\frac1N\E\log\int_{\|\sigma\|^2\le NK}
       \exp\left\{
         \sum_{\nu=1}^{M_N}
           u\left(\frac{g_\nu\cdot\sigma}{\sqrt N}\right)
       \right\}\mu^{\otimes N}(d\sigma).
\end{align}
The integral retains the prior mass of the ball. Write $p_N^\mu(u)$ for the same pressure with integration over all of $\mathbb R^N$.

For a standard Gaussian variable $z$, set
\begin{align}
 \Lambda_\mu(p,a)
 &:=\E_z\log\int_{\mathbb R}
       e^{\sqrt p\,zx-a x^2/2}\,\mu(dx),
 \qquad p\ge0,\quad a\in\mathbb R.
\end{align}
We allow $\Lambda_\mu(p,a)=+\infty$; only finite trial values contribute to the optimization below. Every $a>0$ gives a finite value. Define
\begin{align}
 \mathcal U_\mu(\rho)
 &:=\inf_{\substack{p\ge0\\a\in\mathbb R}}
   \left\{
     \Lambda_\mu(p,a)+\frac{a-p}{2}\rho
     +\max_{0\le q\le\rho}
        \left[
          \frac{pq}{2}+\alpha\Psi_{\rho,1}^u(q)
        \right]
   \right\}.
 \label{eq:product-radial-functional}
\end{align}
At zero radius we use the continuous extension $\Psi_{0,1}^u(0)=u(0)$.

\begin{cor}[Product priors and radial localization]
\label{cor:main-shell}
For every bounded Lipschitz utility and every finite $K>0$,
\begin{align}
 \limsup_{N\to\infty}p_N^{\mu,K}(u)
 &\le\sup_{0\le\rho\le K}\mathcal U_\mu(\rho).
 \label{eq:main-shell}
\end{align}
No log-concavity of $\mu$ is required. If
$\int_{\mathbb R}e^{c x^2}\,\mu(dx)<\infty$ for some $c>0$, then
\begin{align}
 \limsup_{N\to\infty}p_N^\mu(u)
 &\le\sup_{\rho\ge0}\mathcal U_\mu(\rho).
 \label{eq:main-product-prior}
\end{align}
\end{cor}

\subsection{Exact free energy for Gaussian-mixture classification}
\label{sec:main-closure}
We now consider binary classification on Gaussian-mixture data. Each input is a standard Gaussian vector shifted along a common centroid, in the direction determined by its label. The loss is convex and can depend on the label. The weight prior is log-concave and factorized, with quadratic confinement. The scalar bound~\eqref{eq:main-rs-upper} applies after localizing the norm of the weights and their alignment with the centroid.

For the Gaussian-mixture model, we use the scalar notation of~\cite{CCGM26}, with $r$ denoting a scalar conjugate parameter. Let $M_N=\lfloor\alpha N\rfloor$ and
\begin{align}
 g_\mu&=Z_\mu+\lambda y_\mu\theta/\sqrt N,
 &y_\mu&\sim\tfrac12(\delta_{-1}+\delta_1),\\
 p_N(\beta,\lambda)
 &=N^{-1}\E\log\int_{\R^N}e^{-\beta H_N(\sigma)}\,d\sigma,\\
 -H_N(\sigma)
 &=\sum_{\mu\le M_N}u_{y_\mu}(g_\mu\cdot\sigma/\sqrt N)
       -\sum_i\phi(\sigma_i)-\tfrac12\kappa\|\sigma\|^2.
\end{align}
Fix a positive inverse temperature $\beta$ and confinement strength $\kappa$. The centroid coordinates are i.i.d., independent of the remaining disorder, have unit second moment, and satisfy a Poincar\'e inequality. We assume H1--H4 of~\cite{CCGM26}: the utility is concave and non-affine, and the prior potential is convex. Their regularity and growth bounds are
\begin{align*}
 &u_y,\phi\in C^2(\R),\qquad u_y\le0,\qquad\phi\ge0,\\
 &u_y(x)\ge-C(1+x^2),\qquad |u_y'(x)|\le C(1+|x|),\\
 &\|u_y''\|_\infty+\|\phi'\|_\infty +\|\phi''\|_\infty\le C,\\
 &|u_{+1}(x)-u_{-1}(x)|\le C(1+|x|).
\end{align*}

Define
\begin{align}
 \Psi_{\beta u}(\rho,q,m)
 &=\E_{y,v}\log\E_\xi
     e^{\beta u_y(\lambda ym+\sqrt q\,v+\sqrt{\rho-q}\,\xi)},\\
 \Lambda_\phi(r,\delta,h)
 &=\E_{z,\theta}\log\int_\R
 e^{-\beta\phi(x)-\beta(\kappa+\delta)x^2/2
                     +\beta(\sqrt r\,z+\lambda h\theta)x}\,dx,\\
 \Phi_u(\rho,q,m,r,\delta,h)
 &=\Lambda_\phi(r,\delta,h)+\tfrac12\beta\delta\rho
       -\tfrac12\beta^2r(\rho-q)
       +\alpha\Psi_{\beta u}(\rho,q,m)-\beta\lambda hm,\\
 \widehat D_\rho&=[0,\rho]\times[-\sqrt\rho,\sqrt\rho],\\
 T_r&=[0,\alpha C]\times[-\sqrt{\alpha r},\sqrt{\alpha r}],\\
 \widehat\Phi_u^\star(\rho,r)
 &=\sup_{(q,m)\in\widehat D_\rho}
                 \inf_{(\delta,h)\in T_r}\Phi_u(\rho,q,m,r,\delta,h).
\end{align}
The enlarged set $\widehat D_\rho$ is used consistently in both bounds. We do not infer equality of variational values merely from the location of interior stationary points.

\begin{thm}[Pressure formula]
\label{thm:main-closure}
Under the preceding hypotheses,
\begin{align}
 \lim_{N\to\infty}p_N(\beta,\lambda)
 =\sup_{\rho\ge0}\inf_{r\ge0}\widehat\Phi_u^\star(\rho,r).
 \label{eq:exact-closure}
\end{align}
No interchange of the outer $\sup_\rho$ and $\inf_r$ is assumed. 
\end{thm}

Appendix~\ref{app:enlarged-lower} extends the lower bound to the overlap domain used here. Section~\ref{sec:closure-proof} proves the matching upper bound.

\subsection{Training loss and test error}
\label{sec:main-learning}

The variational parameters in the pressure formula also determine the limiting training loss and the score on a fresh example for a weight vector drawn from the Gibbs distribution. Under the assumptions below, the fresh score conditional on its label has a Gaussian limit. Its mean depends on alignment with the centroid, and its variance is the limiting squared norm per weight.

For training loss, let $p_N^{\rm tr}(a)$ be the pressure with $u_y$ replaced by $a u_y$, for positive $a$ near one. To extract a test observable, take $W_y\in C_b^2(\R)$ and introduce an independent block of $M_N'=\lfloor\alpha'N\rfloor$ examples, with $\alpha'>0$. These examples share the centroid with the training data, but their labels and Gaussian noises are independent conditional on it. Set
\begin{align}
 g_j'&=Z_j'+\lambda y_j'\theta/\sqrt N,
 &S_j'(\sigma)&=g_j'\cdot\sigma/\sqrt N,
 \nonumber\\
 u_y^\circ(s)&=u_y(s)-\frac{s^2}{2},
 &U_N'(t;\sigma)
 &=\sum_{j=1}^{M_N'}
       \left[u_{y_j'}^\circ(S_j'(\sigma))
                     +tW_{y_j'}(S_j'(\sigma))\right],
 \nonumber\\
 \widetilde p_N(\gamma,t)
 &=\frac1N\E\log\int_{\R^N}
       e^{-\beta H_N(\sigma)+\beta\gamma U_N'(t;\sigma)}
       \,d\sigma.
 \label{eq:learning-probe-pressure}
\end{align}
Here $\gamma\ge0$ controls the strength of the added block. Choose $t_0>0$ so that
\begin{align*}
 t_0\max_y\max_{0\le j\le2}\|W_y^{(j)}\|_\infty\le\frac12.
\end{align*}
The auxiliary variational formula has one pattern term for each data block, as specified in Lemma~\ref{lem:blocks}.

\begin{cor}[Learning observables]
\label{cor:learning}
Assume the hypotheses of Theorem~\ref{thm:main-closure}. Suppose the variational extrema for the training perturbation and the auxiliary models above are attained on fixed compact sets for $a$ near one, $0\le\gamma\le\gamma_0$, and $|t|\le t_0$. Suppose that, for $a$ near one and for $0\le\gamma\le\gamma_0$ at $t=0$, there is a maximizing radius $\rho>0$ at which the minimizer in $r$ is unique, and select such a radius for each parameter value. The inner saddle point at this radius and this $r$ is then unique, by strict concavity and strict convexity; for $\lambda=0$ this holds after omitting the alignment variables. Uniqueness of the maximizing radius is not required. Denote the corresponding unperturbed parameters by $(\rho^*,q^*,m^*)$, the training parameters by $(\rho_a,q_a,m_a)$, and the auxiliary parameters at $t=0$ by $(\rho_\gamma,q_\gamma,m_\gamma)$. Assume
\begin{align*}
 (\rho_a,q_a,m_a)&\longrightarrow(\rho^*,q^*,m^*)
       &&\text{as }a\to1,\\
 (\rho_\gamma,q_\gamma,m_\gamma)
       &\longrightarrow(\rho^*,q^*,m^*)
       &&\text{as }\gamma\downarrow0.
\end{align*}
Write
\begin{align*}
 \nu^*=\lambda ym^*+\sqrt{q^*}\,v
                         +\sqrt{\rho^*-q^*}\,\xi.
\end{align*}
Then
\begin{align}
 \varepsilon_t
 &:=-\lim_{N\to\infty}\frac1{M_N}
       \E\left\langle
          \sum_{\mu=1}^{M_N}
             u_{y_\mu}(g_\mu\cdot\sigma/\sqrt N)
       \right\rangle
 =-\E_{y,v}
       \frac{\E_\xi u_y(\nu^*)e^{\beta u_y(\nu^*)}}
            {\E_\xi e^{\beta u_y(\nu^*)}},
 \label{eq:training-observable}\\
 \varepsilon_g^W
 &:=\lim_{N\to\infty}
       \E\left\langle W_{y'}(g'\cdot\sigma/\sqrt N)\right\rangle
 =\E_{y,v,\xi}W_y(\nu^*)
 =\E_{y,Z}W_y(\lambda ym^*+\sqrt{\rho^*}\,Z).
 \label{eq:test-observable}
\end{align}
The test example $(g',y')$ is independent of the training data conditional on the centroid.

If the preceding compactness and selection assumptions hold for every pair $W_y\in C_b^2(\R)$, using the same unperturbed triple and the same auxiliary parameter selection at $t=0$, and $\rho^*>0$, the Gibbs-sampled misclassification error satisfies
\begin{align}
 \varepsilon_g
 &:=\lim_{N\to\infty}
       \E\left\langle
          \mathbf1_{\{y'g'\cdot\sigma/\sqrt N<0\}}
       \right\rangle
 =\mathcal G\left(\frac{\lambda m^*}{\sqrt{\rho^*}}\right),
 \qquad
 \mathcal G(x)=\int_x^\infty
                    \frac{e^{-z^2/2}}{\sqrt{2\pi}}\,dz.
 \label{eq:learning-classification}
\end{align}
The same conclusions hold with the independent external fields of Corollary~\ref{cor:fields}, under the same assumptions.
\end{cor}

Section~\ref{sec:learning-proof} proves the corollary using the extension of the pressure formula to several data blocks.

\subsection{Independent external fields}
\label{sec:main-fields}

\begin{cor}[Independent external fields]
\label{cor:fields}
Under the assumptions of Theorem~\ref{thm:main-closure}, let
\begin{align}
 p_N^{b,\eta}
 &=\frac1N\E\log\int_{\R^N}
   \exp\left\{-\beta H_N(\sigma)
       +\beta\sum_i(b+\eta\zeta_i)\sigma_i\right\}\,d\sigma,
 \qquad b\in\R,\quad\eta\ge0,
\end{align}
where the $\zeta_i$ are independent standard Gaussians, independent of the remaining disorder. Define
\begin{align}
 \Lambda_\phi^{b,\eta}(r,\delta,h)
 &=\E_{z,\theta}\log\int_\R
   e^{-\beta\phi(x)-\beta(\kappa+\delta)x^2/2
       +\beta(b+\sqrt{r+\eta^2}\,z+\lambda h\theta)x}\,dx,\\
 \Phi_u^{b,\eta}
 &=\Phi_u-\Lambda_\phi+\Lambda_\phi^{b,\eta}.
\end{align}
Then
\begin{align}
 \lim_{N\to\infty}p_N^{b,\eta}
 =\sup_{\rho\ge0}\inf_{r\ge0}
    \sup_{(q,m)\in\widehat D_\rho}
    \inf_{(\delta,h)\in T_r}
       \Phi_u^{b,\eta}(\rho,q,m,r,\delta,h).
 \label{eq:fields-closure}
\end{align}
When $\lambda=0$, the redundant alignment variables are omitted.
\end{cor}

\begin{remark}[The Gaussian-prior specialization]
With zero signal, zero deterministic field, no additional prior potential, and a label-independent utility, this gives the Shcherbina--Tirozzi model with an independent Gaussian field. Corollary~\ref{cor:fields} identifies its pressure without assuming uniqueness of the self-consistency equations. At unit inverse temperature, the confinement parameter in~\cite[Chapter~3, Research Problem~3.1.2]{Tala_vol1} is half the coefficient used here. The companion study~\cite{CCMST26} treats this specialization directly and for pattern densities below 10, separately identifies the physical overlaps.
\end{remark}

Section~\ref{sec:fields-proof} proves the external-field extension.

\subsection{Idea of the proof}
\label{sec:idea}

We prove the spherical bounds in Theorem~\ref{thm:main-pc} by continuously replacing the training examples with a Gaussian field, following Guerra's interpolation method and its adaptive form~\cite{Guerra_upper_bound,interp_guerra_2002,adaptive_original,adaptive_CW}. This replacement is parameterized by a continuous parameter, that we refer to as time. The total variation of the pressure along this interpolation is evaluated as the integrated derivative of an interpolating pressure. At the final time, the pressure involves only the Gaussian field and the weight prior. For intermediate times, among the various terms, the variation contains also a remainder that we control with techniques imported from spin-glass theory, such as Ghirlanda--Guerra (GG) identities \cite{GhirlandaGuerra98}, and an appropriate choice of the interpolating velocity. The optimal velocity choice involves a function of the overlaps, which measure how similar two weight vectors drawn from the Gibbs distribution are. For problems as the ones treated here, the choice of the adaptive velocity has to be compatible with the Ghirlanda--Guerra identities, which are induced by a suitable tilting of the Gibbs measure. One of the main technical contributions of this paper is to show that there exists a choice satisfying such a constraint.

Corollary~\ref{cor:main-shell} follows from standard radial localization argument, that already appears in several spin-glass studies, see for instance \cite{PanchenkoVector18}. The technique relies on the concentration of the self overlap, equivalently the rescaled weight norm, plus an exponential moment controlling the contribution of large weight norms. 

For Gaussian mixtures, we localize both the weight norm and its alignment with the signal. In order to recycle the above results, which hold for bounded losses, we employ a standard truncation argument. Theorem~\ref{thm:main-closure} then gives a matching upper bound for our earlier lower bound~\cite{CCGM26} thus yielding the variational formula for the thermodynamic limit of the pressure.

In Corollary~\ref{cor:learning}, differentiating the pressure with respect to the scale of the training loss gives the training observable. For the test observable, we differentiate with respect to a probe on a fresh set of examples and then send the weight of that set to zero.

\section{Proofs of the general upper bounds}
\label{sec:network-proofs}

We first prove the spherical bounds of Theorem~\ref{thm:main-pc}, then apply them to product priors by radial localization. We use the cascade, perturbation estimates and discrete contact construction developed for Gaussian spin glasses in Appendix~\ref{sec:sg-proofs}.

\subsection{The enriched model and fresh-pattern comparison}

Fix $\rho>0$ and a deterministic reference probability measure $\pi_N$ on $\Sigma_{N,\rho}$, as in Section~\ref{sec:main-sphere}. We use the scalar profile domains $\mathcal K_M$ and $\mathcal K_\rho$. The spin overlap is
\begin{align}
 R_{12}:=\frac{\sigma^1\cdot\sigma^2}{N},
 \qquad R_{11}=\rho.
 \label{eq:pc-fixed-diagonal}
\end{align}
Initially assume that $u$ is bounded and has bounded continuous derivatives through order four. Write
\begin{align*}
 B_u:=\|u\|_\infty,
 \qquad L_u:=\|u'\|_\infty,
 \qquad A_u:=\sup u-\inf u.
\end{align*}

\paragraph{Poisson interpolation.}
Use the cascade $(\nu_\gamma)$ and the scalar Gaussian site fields $z_{i,\gamma}(p)$ from Appendix~\ref{sec:shared-contacts}. Independently, take standard Gaussian patterns $g_\mu\in\mathbb R^N$ and a Poisson number of patterns with law
\begin{align*}
 M_t\sim\operatorname{Pois}\bigl(\alpha N(1-t)\bigr),
 \qquad 0\le t\le1.
\end{align*}
Here $M_t$ counts patterns, while $M$ remains the field covariance cutoff. Define
\begin{align}
 \mathcal H_{N,r}(t,p;\sigma,\gamma)
 &=\sum_{\mu=1}^{M_t}
       u\left(\frac{g_\mu\cdot\sigma}{\sqrt N}\right)
   +\sum_{i=1}^Nz_{i,\gamma}(p)\sigma_i
   -\frac{N\rho p_r}{2},
 \nonumber\\
 F_{N,r}(t,p)
 &=\frac1N\E\log\left[
      \sum_\gamma\nu_\gamma
      \int e^{\mathcal H_{N,r}(t,p;\sigma,\gamma)}
                  \pi_N(d\sigma)\right].
 \label{eq:pc-enriched-model}
\end{align}
For the endpoint and pattern functionals defined in Section~\ref{sec:main-sphere}, we suppress the superscripts:
\begin{align}
 \Gamma_{N,r}(p)&:=\Gamma^\pi_{N,r}(p),
 &
 \Psi_{\rho,r}(q)&:=\Psi_{\rho,r}^u(q).
 \label{eq:pc-Psi}
\end{align}
The interpolation endpoints are
\begin{align}
 p_N&:=F_{N,r}(0,0),
 \label{eq:pc-pressure}\\
 F_{N,r}(1,p)&=\Gamma_{N,r}(p).
 \label{eq:pc-endpoints}
\end{align}
Thus $p_N$ is the Poissonized pressure. Appendix~\ref{app:poissonization} shows that it differs from the fixed-count pressure $p_N^\pi(u)$ by $O(N^{-1/2})$ and removes the temporary smoothness assumption on $u$.

The time derivative follows from the Poisson add-one identity. If $\mathsf M$ has Poisson law with mean $\lambda$, then
\begin{align}
 \frac{d}{d\lambda}\E f(\mathsf M)
 &=\E\bigl[f(\mathsf M+1)-f(\mathsf M)\bigr].
 \label{eq:pc-poisson-identity}
\end{align}
Here $f$ includes the average over the pattern marks. Adding one independent pattern changes the logarithm of the partition function by
\begin{align*}
 \log\left\langle
       e^{u(g\cdot\sigma/\sqrt N)}
     \right\rangle,
\end{align*}
where the brackets refer to the measure before the addition. This quantity has absolute value at most $B_u$, which justifies differentiation of the Poisson series. The identity also applies with the Gaussian site fields and perturbations present.

\paragraph{Contact estimates.}
Apply the perturbation construction of Appendix~\ref{sec:shared-contacts} to the normalized overlap $R_{12}/\rho$. Thus the probe covariances are
\begin{align*}
 C_j(1,2)
 &=T_{12}^{b_j}\left(\frac{R_{12}}{\rho}\right)^{k_j},
 \qquad T_{12}=\frac{L_{12}}r,
\end{align*}
where $(b_j,k_j)$ enumerates the nonzero pairs in $\mathbb N_0^2$. Keep the same weights $c_j$, amplitude cube $D_J$, perturbation scale $s_N$, and penalty coefficient $A\ge6$. With independent Gaussian processes $g_{N,j}$ having these covariances, set
\begin{align}
 Z_N(t,p,x)
 &=\sum_\gamma\nu_\gamma
   \int\exp\left\{
      \mathcal H_{N,r}(t,p;\sigma,\gamma)
      +s_N\sum_{j=1}^Jc_jx_jg_{N,j}(\sigma,\gamma)
   \right\}\pi_N(d\sigma),
 \nonumber\\
 \Phi_N(t,p,x)&=\frac1N\E\log Z_N(t,p,x).
 \label{eq:pc-contacts}
\end{align}
All Gibbs brackets below refer to this perturbed measure. Construct $G,H,\Omega$ from $\Phi_N$ as in~\eqref{eq:sg-contact-definition}, and set $e_N(t,p)=H(t,p)-F_{N,r}(t,p)$.

The concentration estimate needed to apply the preceding contact argument is proved in Appendix~\ref{app:concentration}:
\begin{align}
 v_N
 &:=\sup_{\substack{t\in[0,1],\,p\in\mathcal K_M\\x\in D_J}}
       \E\left|\log Z_N(t,p,x)-\E\log Z_N(t,p,x)\right|
 \le C_{r,M,\rho,\alpha,u,J}\sqrt{N+s_N^2}.
 \label{eq:pc-concentration}
\end{align}
Consequently the scales in~\eqref{eq:contact-scales} are admissible, and the contact estimates of Appendix~\ref{sec:shared-contacts} apply. In particular, the GG defects vanish uniformly over all contacts by~\eqref{eq:contact-GG}, and
\begin{align}
 0\le e_N(t,p)\le C\varepsilon_N.
 \label{eq:pc-contact-estimates}
\end{align}

Conditioning on the patterns and their number makes them part of the disorder common to all leaves. The cascade invariance established in Appendix~\ref{sec:shared-contacts} therefore preserves the entire tree-overlap array under the disorder-averaged Gibbs law. Define the conditional means and variance under the joint disorder--replica law by
\begin{align}
 m_{N,\ell}^x(t,p)
 &:=r\,\E\langle
       R_{12}\mathbf1_{\{L_{12}=\ell\}}
     \rangle_{t,p,x},
 \nonumber\\
 \mathcal V_{N,r}(t,p,x)
 &:=\E\left\langle
       \bigl(R_{12}-m_{N,L_{12}}^x(t,p)\bigr)^2
     \right\rangle_{t,p,x}.
 \label{eq:pc-level-means}
\end{align}
The martingale argument for~\eqref{eq:shared-mean-order}, now using $\|\sigma\|^2=N\rho$, gives
\begin{align}
 m_N^x(t,p)\in\mathcal K_\rho.
 \label{eq:pc-mean-order}
\end{align}
Applying approximate synchronization to $(R_{12}/\rho,T_{12})$ yields the corresponding conditional-variance bound. For every $\eta>0$, choose the required finite probe family; then, for all sufficiently large $N$,
\begin{align}
 \sup_{\substack{t\in[0,1],\,p\in\mathcal K_M\\x\in\Omega(t,p)}}
 \mathcal V_{N,r}(t,p,x)
 &\le\rho^2\left(\frac{12}{r}+\eta r^3\right).
 \label{eq:pc-conditional-concentration}
\end{align}

\paragraph{Replacing a fresh pattern.}
Let $g$ be a standard Gaussian vector independent of the perturbed Gibbs measure, and define
\begin{align}
 \mathcal D_{N,r}(t,p,x)
 &:=\E\log\left\langle
       e^{u(g\cdot\sigma/\sqrt N)}
     \right\rangle_{t,p,x}
       -\Psi_{\rho,r}\bigl(m_N^x(t,p)\bigr).
 \label{eq:pc-replacement-error}
\end{align}
The canonical law of the tree-overlap array and the deterministic profile $m_N^x(t,p)\in\mathcal K_\rho$ allow us to apply Lemma~\ref{lem:pc-fresh-pattern}. It gives
\begin{align}
 |\mathcal D_{N,r}(t,p,x)|
 &\le C_u\,\mathcal V_{N,r}(t,p,x)^{1/2},
 \qquad
 C_u=\frac12L_u^2e^{2A_u}.
 \label{eq:pc-selected-replacement}
\end{align}
Combining this comparison with~\eqref{eq:pc-conditional-concentration}, we obtain
\begin{align}
 \delta_{N,r}
 &:=\sup_{\substack{t\in[0,1],\,p\in\mathcal K_M\\x\in\Omega(t,p)}}
       |\mathcal D_{N,r}(t,p,x)|
 \le C_u\rho\sqrt{\frac{12}{r}+\eta r^3}.
 \label{eq:pc-uniform-replacement}
\end{align}
All constants in the concentration, contact and replacement estimates can be chosen independently of the reference probability measure $\pi_N$ on the sphere.

\subsection{The ordered gradient of the pattern functional}

The monotonicity needed for the adaptive path follows directly from the finite recursion. Fix $q\in\mathcal K_\rho$ and retain the cascade parameters, supplemented by their endpoints:
\begin{align}
 a_0&:=0,
 &a_\ell&:=\frac{\ell}{r}\quad(1\le\ell\le r),
 &q_0&:=0,
 &q_{r+1}&:=\rho,
 \nonumber\\
 d_\ell&:=q_{\ell+1}-q_\ell,
 &&0\le\ell\le r.
\end{align}
Starting from $f_{r+1}(y)=u(y)$, define backwards
\begin{align}
 f_\ell(y)
 &:=\frac1{a_\ell}\log\E_Z
       \exp\left\{a_\ell f_{\ell+1}(y+\sqrt{d_\ell}Z)\right\},
 &&1\le\ell\le r,
 \label{eq:pc-nested-recursion}\\
 f_0(y)&:=\E_Z f_1(y+\sqrt{d_0}Z).
\end{align}
Here $\E_Z$ denotes expectation over a standard Gaussian variable. The cascade recursion~\cite[Theorem~2.9]{Pan13} gives
\begin{align}
 \Psi_{\rho,r}(q)=f_0(0).
 \label{eq:pc-recursion-Psi}
\end{align}
The step with $a_r=1$ performs the Gaussian average of variance $\rho-q_r$ in the definition of the pattern functional. The cascade itself retains the mass parameters $a_1,\ldots,a_{r-1}$.

Define a tilted Markov chain starting from $Y_0=0$. Conditionally on $Y_\ell=y$, sample $Z$ with probability measure
\begin{align}
 \exp\left\{
   a_\ell\left[f_{\ell+1}(y+\sqrt{d_\ell}Z)-f_\ell(y)\right]
 \right\}
 \frac{e^{-Z^2/2}}{\sqrt{2\pi}}\,dZ,
 \qquad
 Y_{\ell+1}:=y+\sqrt{d_\ell}Z,
 \label{eq:pc-tilted-chain}
\end{align}
for $0\le\ell\le r$. These measures are normalized by the recursion; at $\ell=0$ the exponential factor is one. Write $\mathbf E_q$ for expectation under this chain. The ordered-gradient statement below is an equivalent finite-depth formulation of the property established in~\cite[Lemma~7.1]{ChenMourratPerceptron26}, up to sign and indexing conventions.

\begin{prop}[Ordered gradient without concavity]
\label{prop:pc-ordered-gradient}
Set $U_\ell=f_\ell'(Y_\ell)$ for $0\le\ell\le r+1$. Then $(U_\ell)$ is a bounded martingale with respect to the filtration generated by the chain. For $1\le\ell\le r$,
\begin{align}
 \partial_{q_\ell}\Psi_{\rho,r}(q)
 &=-\frac{a_\ell-a_{\ell-1}}2\,\mathbf E_q U_\ell^2
   =-\frac1{2r}\mathbf E_q U_\ell^2,
 \label{eq:pc-pattern-derivative}\\
 0\le-2r\,\partial_{q_1}\Psi_{\rho,r}(q)
 &\le\cdots\le-2r\,\partial_{q_r}\Psi_{\rho,r}(q)
 \le L_u^2.
 \label{eq:pc-ordered-gradient}
\end{align}
These formulas extend continuously to coinciding levels and to $q_1=0$ or $q_r=\rho$. At such boundary points, variations are taken to preserve the nonnegativity, ordering and upper bound of the profile.
\end{prop}

\begin{proof}
Differentiate each step of~\eqref{eq:pc-nested-recursion} with respect to its argument. This gives
\begin{align}
 f_\ell'(Y_\ell)
 &=\mathbf E_q\left[
      f_{\ell+1}'(Y_{\ell+1})
      \,\middle|\,Y_0,\ldots,Y_\ell
    \right].
 \label{eq:pc-derivative-martingale}
\end{align}
The same identity holds at $\ell=0$ by differentiating the Gaussian average defining $f_0$. Thus $(U_\ell)$ is a martingale. Since its terminal value is $u'(Y_{r+1})$, we have $|U_\ell|\le L_u$. Conditional Jensen implies that its second moments are nondecreasing.

To compute the covariance derivative, first suppose that all increments are positive. For a fixed function $f$, define
\begin{align*}
 T_{a,d}f(y)&:=\frac1a\log\E_Z e^{af(y+\sqrt d Z)}
 \quad(a>0),
 &
 T_{0,d}f(y)&:=\E_Z f(y+\sqrt d Z).
\end{align*}
Gaussian differentiation gives
\begin{align}
 \partial_d T_{a,d}f
 &=\frac12\left[
      (T_{a,d}f)''
      +a\bigl((T_{a,d}f)'\bigr)^2
    \right]
 =\frac12\E_{a,d,y}\left[
      f''(y+\sqrt d Z)
      +a\bigl(f'(y+\sqrt d Z)\bigr)^2
    \right],
 \label{eq:pc-transform-heat}
\end{align}
where $\E_{a,d,y}$ denotes expectation under the normalized exponential tilt associated with $T_{a,d}f$. At $a=0$ this is the ordinary Gaussian expectation.

A variation at one stage of the recursion propagates through the preceding stages by their tilted conditional expectations. Increasing $q_\ell$ increases $d_{\ell-1}$ and decreases $d_\ell$ by the same amount. The contribution from the first change, with $f_\ell$ held fixed, is
\begin{align*}
 \frac12\mathbf E_q\left[
   f_\ell''(Y_\ell)+a_{\ell-1}U_\ell^2
 \right].
\end{align*}
The change in $d_\ell$, propagated through the preceding stages, contributes
\begin{align*}
 -\frac12\mathbf E_q\left[
   f_\ell''(Y_\ell)+a_\ell U_\ell^2
 \right].
\end{align*}
The second-derivative terms cancel, proving~\eqref{eq:pc-pattern-derivative}. The ordering of the second moments then gives~\eqref{eq:pc-ordered-gradient}.

The bounded derivatives of the utility justify these differentiations through the finite recursion and give continuous limits when an increment tends to zero. The proof requires no sign condition on $u''$ or on $f_\ell''$.
\end{proof}

For $r=1$, the formula reduces to
\begin{align}
 \Psi_{\rho,1}(q)
 &=\E_Z\log\E_\xi
       e^{u(\sqrt qZ+\sqrt{\rho-q}\,\xi)},
 \nonumber\\
 \partial_q\Psi_{\rho,1}(q)
 &=-\frac12\E_Z
       \left[
         \left.
         \partial_y\log\E_\xi
           e^{u(y+\sqrt{\rho-q}\,\xi)}
         \right|_{y=\sqrt qZ}
       \right]^2
 \le0.
\end{align}
This is the scalar derivative identity used in~\cite{CCGM26}; it holds independently of the concavity assumption imposed elsewhere in that work. Proposition~\ref{prop:pc-ordered-gradient} supplies the ordering across cascade levels needed for the adaptive interpolation.

\subsection{The discrete sum rule and adaptive upper bound}

\paragraph{Derivatives and the sum rule.}
The Poisson identity~\eqref{eq:pc-poisson-identity} and the corrected Gaussian derivative~\eqref{eq:corrected-Gaussian-derivative} give
\begin{align}
 \partial_t\Phi_N(t,p,x)
 &=-\alpha\E\log\left\langle
       e^{u(g\cdot\sigma/\sqrt N)}
     \right\rangle_{t,p,x}=-\alpha\left[
       \Psi_{\rho,r}\bigl(m_N^x(t,p)\bigr)
       +\mathcal D_{N,r}(t,p,x)
     \right],
 \nonumber\\
 \partial_{p_\ell}\Phi_N(t,p,x)
 &=-\frac1{2r}m_{N,\ell}^x(t,p).
 \label{eq:pc-exact-derivatives}
\end{align}
The time derivative has a minus sign because the pattern intensity decreases with $t$. The field derivative includes the diagonal correction already present in the enriched exponent.

Use the Euler construction~\eqref{eq:discrete-contact-path} with scalar profiles in $\mathcal K_M$, and retain the switching gains~\eqref{eq:discrete-switching-gains}. Thus $h=1/n$, $t_k=kh$, and we write
\begin{align*}
 m_k&:=m_N^{x_k}(t_k,p_k),
 &D_k&:=\mathcal D_{N,r}(t_k,p_k,x_k).
\end{align*}
Keeping $x_k$ fixed during the step, the derivatives above yield
\begin{align}
 G(t_{k+1},p_{k+1},x_k)-G(t_k,p_k,x_k)
 &=-h\left[
       \alpha\Psi_{\rho,r}(m_k)
       +\frac12\langle v_k,m_k\rangle_r
       +\alpha D_k
     \right]+E_k.
 \label{eq:pc-frozen-expansion}
\end{align}
Here $E_k$ is the first-order remainder defined in Appendix~\ref{sec:sg-proofs}. At fixed $N,r,M,J,A$, the derivatives in~\eqref{eq:pc-exact-derivatives} are continuous on the compact parameter domain: boundedness of $u$ permits dominated convergence in the Poisson series, while continuity in the field covariances follows as in Appendix~\ref{sec:sg-proofs}. The same uniform-continuity argument therefore gives
\begin{align}
 \sum_{k=0}^{n-1}|E_k|
 &\le\omega_N(h),
 &\omega_N(h)&\longrightarrow0
       \quad\text{as }h\downarrow0.
 \label{eq:pc-mesh-error}
\end{align}
The replacement error $D_k$ is evaluated at the left contact, where~\eqref{eq:pc-uniform-replacement} applies.

\begin{prop}[Discrete sum rule for the network pressure]
\label{prop:pc-discrete-sum}
For every such Euler path,
\begin{align}
 p_N
 &=\Gamma_{N,r}(p_n)
   +h\sum_{k=0}^{n-1}
      \left[
        \frac12\langle v_k,m_k\rangle_r
        +\alpha\Psi_{\rho,r}(m_k)
      \right]
   -\mathcal J_h+\mathcal R_{N,r}^{(h)}.
 \label{eq:pc-discrete-sum}
\end{align}
The remainder satisfies
\begin{align}
 \mathcal R_{N,r}^{(h)}
 &=e_N(1,p_n)-e_N(0,0)
   +\alpha h\sum_{k=0}^{n-1}D_k
   -\sum_{k=0}^{n-1}E_k,
 \nonumber\\
 |\mathcal R_{N,r}^{(h)}|
 &\le C\varepsilon_N+\alpha\delta_{N,r}+\omega_N(h).
 \label{eq:pc-sum-remainder}
\end{align}
\end{prop}

\begin{proof}
Sum~\eqref{eq:pc-frozen-expansion} using the envelope identity~\eqref{eq:discrete-envelope-increment} and the interpolation endpoints. Rearranging gives~\eqref{eq:pc-discrete-sum} and the stated remainder. Its bound follows from~\eqref{eq:pc-contact-estimates}, \eqref{eq:pc-uniform-replacement} and~\eqref{eq:pc-mesh-error}.
\end{proof}

\paragraph{Secant velocities.}
Fix $q\in\mathcal K_\rho$. For $m\in\mathcal K_\rho$, define
\begin{align}
 S_q(m)_\ell
 &:=-2\alpha r\int_0^1
       \partial_{q_\ell}\Psi_{\rho,r}
          \bigl(q+\theta(m-q)\bigr)\,d\theta,
 \nonumber\\
 V_q(t,p,x)&:=S_q\bigl(m_N^x(t,p)\bigr).
 \label{eq:pc-secant-velocity}
\end{align}
Proposition~\ref{prop:pc-ordered-gradient} gives
\begin{align}
 0\le S_q(m)_1\le\cdots\le S_q(m)_r
 &\le\alpha L_u^2.
 \label{eq:pc-velocity-bound}
\end{align}
The fundamental theorem of calculus also gives
\begin{align}
 \frac12\langle S_q(m),m-q\rangle_r
 &=\alpha\bigl[
       \Psi_{\rho,r}(q)-\Psi_{\rho,r}(m)
     \bigr].
 \label{eq:pc-secant-identity}
\end{align}
For $M>\alpha L_u^2$, we may therefore choose $v_k=S_q(m_k)$ in the Euler construction. Substituting~\eqref{eq:pc-secant-identity} into the sum rule and using $h\sum_kv_k=p_n$ yields
\begin{align}
 p_N
 &=\Gamma_{N,r}(p_n)
   +\frac12\langle p_n,q\rangle_r
   +\alpha\Psi_{\rho,r}(q)
   -\mathcal J_h+\mathcal R_{N,r}^{(h)}.
 \label{eq:pc-cancelled-sum}
\end{align}

\begin{thm}[Spherical upper bound without concavity]
\label{thm:pc-upper}
Let $M>\alpha L_u^2$. For every $q\in\mathcal K_\rho$,
\begin{align}
 p_N
 &\le\sup_{p\in\mathcal K_M}
       \left\{
         \Gamma_{N,r}(p)
         +\frac12\langle p,q\rangle_r
         +\alpha\Psi_{\rho,r}(q)
       \right\}
       +C\varepsilon_N+\alpha\delta_{N,r}.
 \label{eq:pc-upper}
\end{align}
Consequently, after choosing the finite probe family for accuracy $\eta$ and taking $N$ sufficiently large,
\begin{align}
 p_N
 &\le\inf_{q\in\mathcal K_\rho}\sup_{p\in\mathcal K_M}
       \left\{
         \Gamma_{N,r}(p)
         +\frac12\langle p,q\rangle_r
         +\alpha\Psi_{\rho,r}(q)
       \right\}
 \nonumber\\
 &\quad+C\varepsilon_N
       +\alpha C_u\rho
          \sqrt{\frac{12}{r}+\eta r^3}.
 \label{eq:pc-minimax-upper}
\end{align}
\end{thm}

\begin{proof}
In~\eqref{eq:pc-cancelled-sum}, discard the nonpositive term $-\mathcal J_h$ and bound the endpoint by the supremum over $\mathcal K_M$. Apply~\eqref{eq:pc-sum-remainder} and let $h\downarrow0$ first, with $N,r,M,J,A$ fixed. This proves~\eqref{eq:pc-upper}. The error is uniform in $q$, so taking the infimum and applying~\eqref{eq:pc-uniform-replacement} proves~\eqref{eq:pc-minimax-upper}.
\end{proof}

We next let $N\to\infty$ with the depth and chosen probe family fixed, then let $\eta\downarrow0$. The remaining error is $O(r^{-1/2})$, uniformly over the spherical reference measure. Together with the removal of Poissonization and smoothness in Appendix~\ref{app:poissonization}, this proves~\eqref{eq:main-pc-hopf}. The error vanishes as the cascade depth tends to infinity.

\paragraph{The continuous limit.}
The compactness argument of the Gaussian proof applies to the same Euler paths, with $N,r,M,J,A,q$ fixed. It selects a Lipschitz path $p$, a time-contact measure $\Pi(dt,dx)=dt\,\mu_t(dx)$, and a Lipschitz nondecreasing function $\mathcal J$, with $\mathcal J(0)=0$. The measures $\mu_t$ are supported on $\Omega(t,p_t)$ almost everywhere, and the limiting identities are
\begin{align}
 &p_0=0,\quad 
 \dot p_t=
 \int_{\Omega(t,p_t)}
 S_q\bigl(m_N^x(t,p_t)\bigr)\,\mu_t(dx),
 \label{eq:pc-selected-dynamics}\\
 &\frac d{dt}H(t,p_t)
   +\frac12\langle\dot p_t,q\rangle_r
   +\alpha\Psi_{\rho,r}(q)
 =-\alpha\int_{\Omega(t,p_t)}
       \mathcal D_{N,r}(t,p_t,x)\,\mu_t(dx)
       +\dot{\mathcal J}(t),
 \label{eq:pc-selected-envelope}
\end{align}
for almost every $t$, with $\dot{\mathcal J}(t)\ge0$. These follow from the same passage to the limit as~\eqref{eq:Euler-selected-dynamics}--\eqref{eq:Euler-selected-envelope}, using the network pressure derivatives~\eqref{eq:pc-exact-derivatives}. The second identity retains the nonnegative switching gains in the continuous construction.

\subsection{Fixed velocities and radial localization}
\label{sec:fixed-velocity}

We first choose the same covariance increment at every Euler step. Fix $v\in\mathcal K_M$ and set $v_k=v$, so that $p_k=t_kv$. Proposition~\ref{prop:pc-discrete-sum} gives
\begin{align}
 p_N
 &\le\Gamma_{N,r}(v)
   +\max_{q\in\mathcal K_\rho}
      \left\{
        \frac12\langle v,q\rangle_r
        +\alpha\Psi_{\rho,r}(q)
      \right\}
   +C\varepsilon_N+\alpha\delta_{N,r}+\omega_N(h).
\end{align}
The error is uniform over $v\in\mathcal K_M$. Taking the mesh limit, optimizing over $v$, and using~\eqref{eq:pc-uniform-replacement} proves~\eqref{eq:main-pc-fixed}, after removal of Poissonization.

The ordered gradient gives a scalar reduction for constant field profiles.

\begin{lemma}[Flattening the overlap path]
\label{lem:flatten}
For every bounded Lipschitz utility and $q\in\mathcal K_\rho$, put $\bar q=r^{-1}\sum_{\ell=1}^r q_\ell$. Then
\begin{align}
 \Psi_{\rho,r}(q)
 &\le\Psi_{\rho,r}(\bar q\mathbf1)
   =\Psi_{\rho,1}(\bar q).
 \label{eq:flatten}
\end{align}
Consequently, for every scalar $p\ge0$,
\begin{align}
 \max_{q\in\mathcal K_\rho}
   \left\{
     \frac p2\bar q+\alpha\Psi_{\rho,r}(q)
   \right\}
 &=
 \max_{0\le q\le\rho}
   \left\{
     \frac{pq}{2}+\alpha\Psi_{\rho,1}(q)
   \right\}.
 \label{eq:flatten-scalar-maximum}
\end{align}
\end{lemma}

\begin{proof}
We give the argument of~\cite[Lemma~3.6]{CCMST26} in the present notation. For smooth $u$, set $q_s=(1-s)q+s\bar q\mathbf1$ for $0\le s\le1$, and write $D_\ell(s)=-2r\,\partial_{q_\ell}\Psi_{\rho,r}(q_s)$. By Proposition~\ref{prop:pc-ordered-gradient}, the sequence $D_\ell(s)$ is nondecreasing. Hence
\begin{align*}
 \frac{d}{ds}\Psi_{\rho,r}(q_s)
 &=\frac1{2r}\sum_{\ell=1}^r D_\ell(s)(q_\ell-\bar q) =\frac1{4r^2}\sum_{\ell,j=1}^r
 \bigl(D_\ell(s)-D_j(s)\bigr)(q_\ell-q_j)\ge0.
\end{align*}
Integrating from zero to one gives the first inequality in~\eqref{eq:flatten}, and the recursion at a constant profile gives the equality. The mollification argument in Appendix~\ref{app:poissonization} extends the inequality to bounded Lipschitz utilities. Flattening preserves the mean overlap, so it gives one inequality in~\eqref{eq:flatten-scalar-maximum}. Constant profiles give the reverse inequality.
\end{proof}

Taking $v=p\mathbf1$ makes the endpoint equal to $\Gamma_{N,1}^\pi(p)$, independently of the cascade depth. Lemma~\ref{lem:flatten}, followed by $r\to\infty$, therefore gives~\eqref{eq:main-rs-upper}. This is the scalar spherical bound also obtained in~\cite[Proposition~3.5]{CCMST26}. The reduction remains valid after averaging over independent pattern labels, as described in Appendix~\ref{app:poissonization}.

\paragraph{Radial localization.}
\label{sec:shell-proof}
We follow the projection argument in~\cite[Proof of Proposition~3.8]{CCMST26}, retaining the one-body integral associated with $\mu$.

Fix $K>0$ and partition $[0,K]$ into finitely many intervals $I_j$ of width at most $d$. Choose representatives $\rho_j>0$ such that $|\rho-\rho_j|\le d$ on $I_j$, with $\rho_j\le d$ for the first interval. Set
\begin{align}
 A_j&:=\{\sigma:\|\sigma\|^2/N\in I_j\},
 &w_{N,j}&:=\mu^{\otimes N}(A_j),
 \nonumber\\
 T_j\sigma&:=\sqrt{N\rho_j}\,
                 \frac{\sigma}{\|\sigma\|},
 &\pi_{N,j}&:=(T_j)_\#
                 \mu^{\otimes N}(\,\cdot\mid A_j).
\end{align}
Omit shells of zero mass. At the origin, choose any image on $\Sigma_{N,\rho_j}$. In every shell,
\begin{align}
 \frac{\|\sigma-T_j\sigma\|}{\sqrt N}\le\sqrt d.
 \label{eq:shell-distance}
\end{align}

As in the companion proof, the Lipschitz bound on $u$ and the Gaussian matrix norm estimate control the projection error by $C\sqrt d$ in the expected pressure. For a fixed partition, bounded-difference concentration over the pattern rows permits passage from the expected maximum of the shell logarithms to the maximum of their expectations. Hence
\begin{align}
 p_N^{\mu,K}(u)
 &\le
 \max_{j:w_{N,j}>0}
   \left\{
     \frac1N\log w_{N,j}
     +p_N^{\pi_{N,j}}(u)
   \right\}
 +C\sqrt d+o_N(1).
 \label{eq:shell-max}
\end{align}
These estimates are independent of the conditional shell measures.

Apply the scalar spherical bound~\eqref{eq:main-rs-upper} to each $\pi_{N,j}$. The shell mass combines with its one-body endpoint. For any fixed $p\ge0$ and $a\in\mathbb R$ with $\Lambda_\mu(p,a)<\infty$,
\begin{align}
 \frac1N\log w_{N,j}
   +\Gamma_{N,1}^{\pi_{N,j}}(p)
 &=\frac1N\E_z\log\int_{A_j}
       e^{\sqrt p\,z\cdot T_j\sigma}
          \mu^{\otimes N}(d\sigma)
       -\frac{p\rho_j}{2}
 \nonumber\\
 &\le
 \Lambda_\mu(p,a)+\frac{a-p}{2}\rho_j
       +\frac{|a|d}{2}+\sqrt{pd}.
 \label{eq:shell-channel}
\end{align}
Indeed, replacing $T_j\sigma$ by $\sigma$ costs at most $\sqrt{pd}$ by~\eqref{eq:shell-distance}. Insert the factor $e^{-a\|\sigma\|^2/2}$ and use
\begin{align*}
 a\|\sigma\|^2\le N\bigl(a\rho_j+|a|d\bigr)
 \qquad\text{on }A_j.
\end{align*}
Extending the remaining integral to $\mathbb R^N$ makes it factorize and gives $\Lambda_\mu(p,a)$. This also explains why either sign of $a$ is permitted.
Adding the scalar pattern maximum to~\eqref{eq:shell-channel} gives the trial expression in~\eqref{eq:product-radial-functional}, up to errors vanishing with $d$.

We justify the optimization after localization by choosing a finite collection of trial pairs before taking the shell width to zero. Fix a real number
\begin{align*}
 b>\sup_{0\le\rho\le K}\mathcal U_\mu(\rho).
\end{align*}
Here $b$ is an upper threshold for the value of the variational expression. Since $\mathcal U_\mu(\rho)$ is its infimum over $p$ and $a$, at each radius $\rho$ we can choose a pair with $\Lambda_\mu(p,a)<\infty$ such that
\begin{align*}
 \Lambda_\mu(p,a)+\frac{a-p}{2}\rho
 +\max_{0\le q\le\rho}
    \left[
      \frac{pq}{2}+\alpha\Psi_{\rho,1}(q)
    \right]
 <b.
\end{align*}
The pair may depend on the radius. For each chosen pair, the expression on the left is continuous in $\rho$, including at zero, so the same pair still gives a value below $b$ throughout a neighborhood of that radius.

These neighborhoods cover $[0,K]$. Compactness therefore allows us to retain finitely many of them, together with their trial pairs. Each shell uses a pair whose neighborhood contains its representative radius $\rho_j$. This finite collection is independent of $N$ and of the shell width $d$: its field parameters fit inside one finite cutoff $M$, and its values of $|a|$ are bounded. Consequently the errors
\begin{align*}
 \frac{|a|d}{2}+\sqrt{pd}
\end{align*}
vanish uniformly over all the chosen pairs as $d\downarrow0$.

Using these pairs in the shell bounds, first let $N\to\infty$ and then $d\downarrow0$. The resulting upper bound is $b$. Letting $b$ decrease to $\sup_{0\le\rho\le K}\mathcal U_\mu(\rho)$ proves~\eqref{eq:main-shell}. If this supremum is $-\infty$, the argument applies to every finite $b$ and gives the same conclusion.

\paragraph{Removing the cutoff.}
Suppose $\int e^{c x^2}\mu(dx)<\infty$ for some $c>0$. Let $Z_N^\mu$ be the full partition function and $Z_{N,>K}$ its contribution from $\|\sigma\|^2>NK$. Boundedness of the utility gives
\begin{align*}
 \frac{Z_{N,>K}}{Z_N^\mu}
 &\le
 \exp\left\{
   N\log\int e^{c x^2}\mu(dx)
   -NcK+M_N\operatorname{osc}(u)
 \right\}.
\end{align*}
For sufficiently large fixed $K$, this ratio decays exponentially in $N$, uniformly in the patterns. The full and restricted pressures therefore differ by a vanishing quantity. Applying~\eqref{eq:main-shell} proves~\eqref{eq:main-product-prior}.

\begin{remark}[Uniformity in the spherical measure]
The projected measures $\pi_{N,j}$ may be singular or nonfactorized. Uniformity of the spherical bounds allows their application to all these measures with the same errors, while the weights $w_{N,j}$ retain the radial mass of the original prior.
\end{remark}

\section{Proofs for the Gaussian-mixture model}
\label{sec:mixture}
We prove the pressure formula in Theorem~\ref{thm:main-closure} and its consequences in Corollaries~\ref{cor:fields} and~\ref{cor:learning}.

\subsection{The matching upper bound}
\label{sec:closure-proof}
\paragraph{Concavity of the pattern functional.}
\label{sec:scalar-concavity}
For $s\ge0$, define
\begin{align}
 f_y(x,s)=\log\E_\xi e^{\beta u_y(x+\sqrt s\,\xi)}.
\end{align}
Since $e^{\beta u_y}$ is log-concave, its convolution with a Gaussian is log-concave \cite{BrascampLieb1976}, and therefore $f_{y,xx}\le0$. The Gaussian heat identity gives
\begin{align}
 2f_{y,s}=f_{y,xx}+f_{y,x}^2.
\end{align}
All expressions below are evaluated at $(x,s)=(\lambda ym+\sqrt q\,v,\rho-q)$. Gaussian integration by parts yields
\begin{align}
 \Psi_q&=-\tfrac12\E f_{y,x}^2,
 &\Psi_m&=\lambda\E y f_{y,x},\\
 \Psi_{qq}&=-\tfrac12\E f_{y,xx}^2+\E f_{y,x}^2f_{y,xx},
 &\Psi_{qm}&=-\lambda\E y f_{y,x}f_{y,xx},\\
 \Psi_{mm}&=\lambda^2\E f_{y,xx}.
\end{align}
Consequently, for every $(a,b)\in\R^2$,
\begin{align}
 D^2_{q,m}\Psi[(a,b),(a,b)]
 =-\tfrac12a^2\E f_{y,xx}^2
       +\E\left[f_{y,xx}(a f_{y,x}-\lambda yb)^2\right]\le0.
 \label{eq:scalar-concavity-proof}
\end{align}
This proves joint concavity on the full set $[0,\rho]\times\R$, as in~\cite[Proposition~4]{CCGM26}. The formulas can first be proved for smooth approximations and $0<q<\rho$, and extended to the boundary by continuity. The stated growth assumptions and Gaussian moments justify the approximation. Non-affinity gives the strictness needed for uniqueness of the inner maximizer when $\rho>0$ and $\lambda>0$; if $\lambda=0$, omit the redundant alignment variables. In particular, a stationary point of the inner concave maximization is a global inner maximizer. No assertion about the outer $(\rho,r)$ extrema follows from this concavity alone.

\begin{remark}[Toland--Singer duality]
\label{rem:duality}
Concavity of the pattern functional also explains the conjugate variational forms used here and in the Shcherbina--Tirozzi companion. Let $g$ be proper and let $h$ be proper, lower semicontinuous, and convex. Their usual convex conjugates satisfy
\begin{align}
 \inf_{x\in\operatorname{dom}g}\{g(x)-h(x)\}
 &=\inf_{y\in\operatorname{dom}h^*}\{h^*(y)-g^*(y)\},\\
 h^*(y)&=\sup_x\{x\cdot y-h(x)\}.
 \label{eq:toland-singer}
\end{align}
The domains are included in the extended-real functions, with the difference interpreted on the domain of the first function; see~\cite[Corollary~2.3]{HiriartUrruty86}. For fixed radius and alignment, the scalar pattern functional is concave and nonincreasing in the overlap. Its negative is therefore convex and nondecreasing. In particular, its monotone conjugate representation is
\begin{align}
 \alpha\Psi_{\beta u}(\rho,q,m)
 =\inf_{r\ge0}\left\{
    \sup_{0\le v\le\rho}
       \left[\alpha\Psi_{\beta u}(\rho,v,m)+\tfrac12\beta^2rv\right]
       -\tfrac12\beta^2rq\right\}.
 \label{eq:pattern-conjugate}
\end{align}
This is the pattern-side conjugacy behind the scalar reductions in~\cite{JeanGLM_PNAS} and our companion paper \cite{CCMST26}. The spin-side conjugacy must also be evaluated to identify a particular reduced potential. In the present proof the exchange of the inner overlap and spin-multiplier optimizations follows from their concave--convex structure. The outer radius and conjugate-field optimizations are kept in their stated order.
\end{remark}

\paragraph{The available lower bound.}
The adaptive argument of~\cite{CCGM26} remains valid on the enlarged overlap domain $[0,\rho]$. Appendix~\ref{app:enlarged-lower} verifies the required change in the growth estimate and proves~\eqref{eq:enlarged-lower}. It therefore suffices to establish the matching upper bound.

\paragraph{A shell and alignment upper bound.}
Set $u_{y,B}=\max\{u_y,-B\}$. Each truncated utility is bounded and Lipschitz: nonpositivity and the bound on $u_y''$ control $u_y'$ on every superlevel set. We apply the spherical theorem to $\beta u_{y,B}$, using smooth approximations if necessary. Concavity of the truncation is not required.

Restrict the squared radius to $[0,K]$, and divide the radius and alignment ranges into intervals of width $d$. Conditional on $\theta$, the projected reference measures are deterministic and independent of the Gaussian pattern noise, so the uniform spherical bound applies to each of them. Replacing the alignment by its interval representative costs $C_Bd$ per spin; radial projection costs $C_B\sqrt d$. These comparisons and the finite maximum over the intervals are justified as in~\eqref{eq:shell-max}. The limiting alignment range is $|m|\le\sqrt\rho$, since
\begin{align*}
 \left|\frac{\theta\cdot\sigma}{N}\right|^2
 \le\frac{\|\theta\|^2}{N}\frac{\|\sigma\|^2}{N},
 \qquad \frac{\|\theta\|^2}{N}\longrightarrow1.
\end{align*}

Choose the constant Gaussian field variance $p=\beta^2r$. In the spin integral, insert the factor
\begin{align*}
 \exp\left\{-\frac{\beta\delta}{2}\|\sigma\|^2
                    +\beta\lambda h\theta\cdot\sigma\right\}
\end{align*}
and compensate it on the localized set. The compensating contribution tends to $\beta\delta\rho/2-\beta\lambda hm$. Dropping the constraints then makes the spin integral factorize, giving $\Lambda_\phi(r,\delta,h)$. The site average converges to its expectation; on compact trial sets its scalar logarithmic integral has an integrable envelope $C(1+z^2+\theta^2)$. The projection and compensation errors also vanish uniformly on such sets. The finite-cover argument following~\eqref{eq:shell-channel} therefore permits optimization over finite trial parameters after localization.

For each radius, use a common trial triple $(r,\delta,h)$ for all alignment intervals, and then maximize over their representatives. This gives
\begin{align}
 \limsup_{N\to\infty}p_N^K(u_B)
 \le\sup_{0\le\rho\le K}\inf_{r\ge0}
       \inf_{(\delta,h)\in T_r}
       \sup_{(q,m)\in\widehat D_\rho}
              \Phi_{u_B}(\rho,q,m,r,\delta,h).
 \label{eq:shell-alignment-upper}
\end{align}
Here the radius cutoff is imposed on the original, unnormalized spin integral. Restricting the trial multipliers to $T_r$ is valid because every pair in this set gives a valid upper bound when the constraints are dropped. The restriction can only increase the infimum; it does not require the unrestricted minimizers to belong to $T_r$.

As $B\to\infty$, the pattern functional decreases to $\Psi_{\beta u}$ uniformly on $0\le q\le\rho\le K$, $|m|\le\sqrt K$. Indeed, the quadratic lower bound on $u_y$ supplies an integrable Gaussian bound for the logarithm. The truncated functionals and their limit are continuous, so Dini's theorem gives uniform convergence. This error is independent of $(r,\delta,h)$ and hence remains uniform through the optimizations in~\eqref{eq:shell-alignment-upper}. Since $p_N^K(u)\le p_N^K(u_B)$, the same upper bound follows for $u$.

We now use the joint concavity in $(q,m)$ proved above, as in~\cite[Proposition~4]{CCGM26}. For fixed $(\rho,r)$, the functional is convex in $(\delta,h)$, and both inner domains are compact and convex. Sion's theorem~\cite{Sion1958} gives
\begin{align}
 \inf_{(\delta,h)\in T_r}
       \sup_{(q,m)\in\widehat D_\rho}\Phi_u
 &=\sup_{(q,m)\in\widehat D_\rho}
       \inf_{(\delta,h)\in T_r}\Phi_u
 =\widehat\Phi_u^\star(\rho,r).
 \label{eq:closure-minimax}
\end{align}
Thus alignment and overlap are treated together in the same inner maximization. The radius and $r$ optimizations retain their original order.

\paragraph{Removing the radius cutoff.}
The utilities are unbounded below, so the tail comparison in the proof of Corollary~\ref{cor:main-shell} does not apply as it stands. Let $K\ge1$, and write $Z_N^K$ and $Z_{N,>K}$ for the contributions of $\|\sigma\|^2\le NK$ and of $\|\sigma\|^2>NK$ to the partition function. The cube $[-1,1]^N$ is contained in the ball $\|\sigma\|^2\le NK$. Jensen's inequality for the uniform probability on this cube, together with the quadratic lower bound on the utilities, gives
\begin{align*}
 \frac1N\log Z_N^K\ge-A_N,
 \qquad
 A_N=C_1+\frac{C_2}{N^2}\sum_{\mu\le M_N}\|g_\mu\|^2 .
\end{align*}
The second moment of $A_N$ is bounded uniformly in $N$: the Gaussian part is a normalized chi-square variable, and the centroid has a finite fourth moment by its Poincar\'e inequality. For the tail, the nonpositive utilities and the nonnegative prior potential give
\begin{align*}
 \frac1N\log Z_{N,>K}
 \le\frac1N\log\int_{\|\sigma\|^2>NK}e^{-\beta\kappa\|\sigma\|^2/2}\,d\sigma
 \le C_0-cK,
 \qquad c=\frac{\beta\kappa}{4}.
\end{align*}
Since $(x-cK)_+\le x^2/(cK)$ for $x\ge0$,
\begin{align}
 0\le p_N(u)-p_N^K(u)
 {}\le\E\bigl(A_N+C_0-cK\bigr)_++\frac{\log2}{N}
 \le \frac{C}{K}+\frac{\log2}{N},
 \qquad K\ge1,
 \label{eq:confined-tail}
\end{align}
where $C$ is independent of $N$ and $K$. We may therefore send $K\to\infty$ after the thermodynamic limit.

The upper bound includes $\rho=0$, while the lower bound~\eqref{eq:enlarged-lower} is proved for $\rho>0$. This leaves no gap. The one-body term $\Lambda_\phi$ grows linearly in $r$, uniformly over the bounded range of $\delta$. For small $\rho$ the infimum over $r$ is therefore attained in a fixed bounded interval, on which the potential is continuous down to $\rho=0$. Hence the value $\inf_{r\ge0}\widehat\Phi_u^\star(\rho,r)$ is continuous at $\rho=0$, and its suprema over $\rho\ge0$ and over $\rho>0$ coincide.

Combining~\eqref{eq:shell-alignment-upper}--\eqref{eq:closure-minimax} with the lower bound~\eqref{eq:enlarged-lower} proves Theorem~\ref{thm:main-closure}.

\subsection{Independent external fields}
\label{sec:fields-proof}

\begin{proof}
Write $a_i=b+\eta\zeta_i$ and keep $\beta a\cdot\sigma$ fixed throughout both interpolations. It contributes no time derivative. At the one-body endpoint, the independent Gaussian fields combine into a field of variance $r+\eta^2$, giving $\Lambda_\phi^{b,\eta}$.

For the lower bound, linear fields preserve the Gibbs curvature bound $\beta\kappa I$. The coercivity argument for the moment estimates is unchanged except for the additional term $a\cdot\sigma$. Young's inequality absorbs this term into part of the quadratic confinement, adding a contribution proportional to $\|a\|^2/N$ to the normalized moment bounds. Since this quantity has uniformly bounded moments of every fixed order, the required estimates remain uniform in $N$. It is also straightforward to check that additional disorder preserves concentration, via Gaussian Poincaré and Brascamp-Lieb inequalities.

For the upper bound, condition on $(\theta,\zeta)$ and include the field in the spherical reference measure. The uniformity in Theorem~\ref{thm:main-pc} permits this directly. If $\tau$ is the projection onto a shell of squared-radius width $d$, then
\begin{align*}
 \frac{|a\cdot(\sigma-\tau)|}{N}
 &\le\sqrt d\,\frac{\|a\|}{\sqrt N},\quad
 |a\cdot\sigma| \le\frac{\kappa}{4}\|\sigma\|^2+\frac{\|a\|^2}{\kappa}.
\end{align*}
The first estimate controls the projection error; the second preserves the moment and tail bounds. Since $\|a\|^2/N$ has uniformly bounded moments of every fixed order, the localization, inner minimax argument, and removal of the radius cutoff proceed as before, with the modified one-body endpoint.
\end{proof}

\subsection{Learning observables}
\label{sec:learning-proof}

Use the perturbations defined in Section~\ref{sec:main-learning}. For the stated choice of $t_0$ and all $|t|\le t_0$, the auxiliary utility satisfies
\begin{align*}
 (u_y^\circ+tW_y)''\le-\frac12.
\end{align*}
Thus the perturbed utilities are concave for either sign of $t$, regardless of whether the original utility is strictly concave. They satisfy the required growth bounds and are bounded above by $1/2$. Subtracting this fixed constant makes them nonpositive without changing any $t$-derivative or Gibbs average.

\begin{lemma}[Finitely many pattern blocks]
\label{lem:blocks}
Consider finitely many pattern blocks $b$, with $M_{b,N}/N\to\alpha_b>0$. The blocks share the centroid, and their labels and Gaussian noises are independent conditionally on it. Let their utilities $v_{b,y}$ be concave and satisfy the regularity and growth bounds of Theorem~\ref{thm:main-closure} with common constants, at least one of them being non-affine. Then the pressure formula~\eqref{eq:exact-closure} holds with the pattern term of $\Phi_u$ replaced by
\begin{align*}
 \sum_b\alpha_b\Psi_{\beta v_b}(\rho,q,m),
\end{align*}
and with the multiplier set $T_r$ replaced by
\begin{align*}
0\le\delta\le\sum_b\alpha_b\sup_y\|v_{b,y}''\|_\infty,
 \qquad
 h^2\le\Bigl(\sum_b\alpha_b\Bigr)r .
\end{align*}
\end{lemma}

\begin{proof} 
Both interpolations are sums over patterns. In the upper bound each block is Poissonized independently and contributes its own fresh-pattern term, so the spherical bound and the localization of Section~\ref{sec:closure-proof} apply with the sum of the pattern functionals. In the lower bound of Appendix~\ref{app:enlarged-lower} the sum rule, the curvature bound on $\dot\delta$ and the Cauchy--Schwarz bound on $\dot h$ are obtained by summing over the blocks, which gives the stated multiplier set.
\end{proof}

\begin{proof}
By Lemma~\ref{lem:blocks}, the pressure identification extends to the two independent pattern blocks by adding their scalar pattern functionals:
\begin{align*}
 \alpha\Psi_{\beta u}(\rho,q,m)
 +\alpha'\Psi_{\beta\gamma(u^\circ+tW)}(\rho,q,m).
\end{align*}
Choose the multiplier bounds uniformly over the perturbation neighborhood. For example, if $C_1$ bounds $\|(u_y^\circ+tW_y)''\|_\infty$, one may use
\begin{align*}
 0\le\delta\le\alpha C+\alpha'\gamma_0C_1,
 \qquad
 h^2\le(\alpha+\alpha')r.
\end{align*}
These bounds contain the lower-interpolation endpoints and give valid trials for the upper bound. For the training perturbation, the confinement-multiplier bound is enlarged uniformly over the chosen $a$-interval.

\paragraph{Response estimates.}
The Gibbs curvature remains at least $\beta\kappa I$. Let
\begin{align*}
 V_N'(\sigma)=\sum_{j=1}^{M_N'}W_{y_j'}(S_j'(\sigma)).
\end{align*}
The moment estimates of~{\cite[Proposition~6 and Appendix~D]{CCGM26}}, the linear growth of $(u_y^\circ)'$, and the Gaussian matrix-norm bounds give
\begin{align*}
 \frac1N\E\left\langle
       \|\nabla_\sigma U_N'(t)\|^2
       +\|\nabla_\sigma V_N'\|^2
       \right\rangle_{\gamma,t}\le C_W.
\end{align*}
Brascamp--Lieb therefore yields, uniformly in $N$ and on these parameter ranges,
\begin{align}
 \E\operatorname{Var}_{\gamma,t}(U_N'(t))
 +\E\operatorname{Var}_{\gamma,t}(V_N')
 &\le C_WN,
 \nonumber\\
 0\le\partial_t^2\widetilde p_N(\gamma,t)
 &=\frac{\beta^2\gamma^2}{N}
       \E\operatorname{Var}_{\gamma,t}(V_N')
 \le C_W\gamma^2.
 \label{eq:learning-response}
\end{align}
The same argument applied to the training sum gives
\begin{align*}
 0\le\partial_a^2p_N^{\rm tr}(a)\le C.
\end{align*}
Together with pressure convergence, these bounds give differentiability of the limiting pressures and convergence of their first derivatives in $a$ and $t$.

\paragraph{Training loss.}
With $\alpha_N=M_N/N$, differentiation at finite $N$ gives
\begin{align*}
 \partial_a p_N^{\rm tr}(a)
 &=\frac\beta N\E\left\langle
       \sum_{\mu=1}^{M_N}
          u_{y_\mu}(g_\mu\cdot\sigma/\sqrt N)
       \right\rangle_a.
\end{align*}
The compactness and selection assumptions allow the envelope derivative of the variational formula to be evaluated at the selected parameters. Indeed, the response estimates imply that the limiting pressure is differentiable in $a$. Keep the selected maximizing radius $\rho^*$ fixed while varying $a$ near one. The pressure dominates this fixed-radius variational value, with equality at $a=1$. At fixed radius and $r$, uniqueness of the inner saddle point permits differentiation of its value by the saddle-point envelope theorem. Uniqueness of the minimizing $r$ then permits differentiation of the infimum by Danskin's theorem. The assumed compactness and continuity of the parameter derivatives justify these applications. The fixed-radius value is therefore differentiable at $a=1$, and its derivative equals that of the pressure because their difference has a minimum there. For the test observable, apply the same argument at each fixed $\gamma>0$, keeping the selected radius $\rho_\gamma$ fixed while varying $t$ around zero. Hence
\begin{align*}
 \partial_a p^{\rm tr}(1)
 &=\alpha\beta\E_{y,v}
       \frac{\E_\xi u_y(\nu^*)e^{\beta u_y(\nu^*)}}
            {\E_\xi e^{\beta u_y(\nu^*)}},\quad
 \varepsilon_t=-\lim_{N\to\infty}
       \frac{\partial_a p_N^{\rm tr}(1)}{\beta\alpha_N}
 =-\frac{\partial_a p^{\rm tr}(1)}{\beta\alpha}.
\end{align*}

\paragraph{The test observable.}
First fix $\gamma>0$ and differentiate in $t$. Exchangeability of the added examples gives the exact identity
\begin{align}
 \partial_t\widetilde p_N(\gamma,0)
 &=\beta\gamma\alpha_N'
       \E\left\langle
          W_{y_1'}(S_1'(\sigma))
       \right\rangle_{\gamma,0},
 \qquad
 \alpha_N'=\frac{M_N'}N.
 \label{eq:learning-t-derivative}
\end{align}
Take $N\to\infty$ at this fixed positive $\gamma$, using~\eqref{eq:learning-response}. The envelope derivative gives
\begin{align}
 \lim_{N\to\infty}
       \E\left\langle W_{y_1'}(S_1'(\sigma))
                         \right\rangle_{\gamma,0}
 &=\frac{\partial_t\widetilde p(\gamma,0)}
          {\beta\gamma\alpha'}
=\E_{y,v}
       \frac{\E_\xi W_y(\nu_\gamma)
                        e^{\beta\gamma u_y^\circ(\nu_\gamma)}}
            {\E_\xi e^{\beta\gamma u_y^\circ(\nu_\gamma)}},
 \label{eq:learning-scalar-response}
\end{align}with $\nu_\gamma=\lambda ym_\gamma+\sqrt{q_\gamma}\,v+ \sqrt{\rho_\gamma-q_\gamma}\,\xi$.

The example on the left still contributes to the Gibbs weight. To remove that contribution, differentiate its block average in $\gamma$:
\begin{align*}
 \frac{d}{d\gamma}
       \E\left\langle\frac{V_N'}{M_N'}\right\rangle_{\gamma,0}
 &=\frac{\beta}{M_N'}
       \E\operatorname{Cov}_{\gamma,0}
                \bigl(V_N',U_N'(0)\bigr).
\end{align*}
Cauchy--Schwarz and~\eqref{eq:learning-response} bound this derivative by a constant independent of $N$. At $\gamma=0$ the entire added block is absent from the Gibbs weight. Integrating from zero to $\gamma$ therefore gives
\begin{align}
 \left|
 \E\left\langle W_{y_1'}(S_1'(\sigma))\right\rangle_{\gamma,0}
 -\E\left\langle W_{y'}(g'\cdot\sigma/\sqrt N)\right\rangle
 \right|
 &\le C_W\gamma.
 \label{eq:learning-block-removal}
\end{align}
Here the brackets in the second term refer to the original model, and its test example is independent conditional on the centroid.

We may now first take $N\to\infty$ at fixed $\gamma>0$ in~\eqref{eq:learning-scalar-response}, and then let $\gamma\downarrow0$. Stability of the selected parameters and boundedness of $W_y$ remove the scalar exponential tilt. The uniform estimate~\eqref{eq:learning-block-removal} identifies the result with the independent-test limit, proving~\eqref{eq:test-observable}. The two Gaussian terms in $\nu^*$ combine into one of variance $\rho^*$.

\paragraph{Misclassification.}
The auxiliary quadratic term makes the preceding argument available for every bounded smooth test function with bounded first and second derivatives. Under the stated assumptions for this class, the joint law of the fresh label and margin therefore converges weakly to
\begin{align*}
 \left(y,\lambda ym^*+\sqrt{\rho^*}\,Z\right).
\end{align*}
When $\rho^*>0$, this law assigns zero probability to a zero margin. The misclassification event is consequently a continuity set for the limiting law. Its probability converges, and multiplication of the margin by $y$ gives~\eqref{eq:learning-classification}.

Independent external fields preserve the curvature and response estimates, so the same proof applies to Corollary~\ref{cor:fields}.
\end{proof}

The pressure formula thus removes the matching-bounds assumption from the learning formulas of~\cite{CCGM26}, while retaining explicit assumptions on variational parameter selection. A zero-temperature conclusion additionally requires convergence and selection of the ground-state parameters and control of that limit, as in~\cite{CCGM26}. Related scalar-channel and marginal results appear in~\cite{JeanGLM_PNAS,BarbierPanchenkoSaenz2022,Barbier_regression,SaenzSur2026,SurCandes2019,FanKoEtAl25}; connections with convex classification asymptotics include~\cite{Aubin2020Perceptron,Loureiro2021GMM,mignacco20a_GMM_Gordon,GerbelotAbbaraKrzakala2023,montanari2019generalization}.

\section{Conclusions}

For single-layer networks with Gaussian inputs and bounded Lipschitz losses, adaptive interpolation gives free-energy lower bounds, or pressure upper bounds, that hold uniformly over weight priors on a sphere. The proof selects the adaptive fields and the overlap perturbations together at each step. The same estimates apply to projected shell priors. For product priors, a quadratic exponential moment lets us remove the radius cutoff.

For Gaussian-mixture classification with convex losses and the confined log-concave product priors studied in~\cite{CCGM26}, the scalar upper bound completes the exact free-energy formula. The radius and adaptive field optimizations retain the order of the earlier lower bound. The formula justifies the training and test error expressions under the stated perturbation and parameter-selection hypotheses.

A matching lower bound from the contact-point construction remains open for general losses and priors. 

\appendix

\section{Gaussian spin glasses}
\label{sec:sg-proofs}
\label{sec:proofs}

We give the Gaussian spin-glass upper bound and the contact-point construction used in its proof and in Section~\ref{sec:network-proofs}. The cascade variational framework goes back to~\cite{SherringtonKirkpatrick75,Parisi80,Ruelle87,AizenmanSimsStarr03,TalagrandParisi06}. The overlap identities and synchronization results underlying the construction are developed in~\cite{GhirlandaGuerra98,AizenmanContucci98,PanchenkoUltrametricity13,PanchenkoMultispecies15}. For variational results on nonconvex Gaussian models, see~\cite{Mou21,MourratVector23,ChenMourrat25,ChenIssaMourrat26}. Related interpolation results appear in~\cite{AlbericiCamilliContucciMingioneJSP21,AlbericiCamilliContucciMingioneCMP21,UnifiedNonconvexSpinGlasses}. See also~\cite{EnglerKo26} for synchronization in enriched models.

\subsection{Model and upper bound}
\label{app:sg-model}

Partition the sites into $S$ species and define their proportions and overlaps by
\begin{align}
 \lambda_{s,N}
 &=\frac{|I_s|}{N}\longrightarrow\lambda_s>0,
 &\boldsymbol\lambda_N
 &=(\lambda_{s,N})_{s\le S},\\
 R_s(\sigma,\tau)
 &=\frac1N\sum_{i\in I_s}\sigma_i\tau_i,
 &R(\sigma,\tau)
 &=(R_s(\sigma,\tau))_{s\le S},
 \qquad \sigma,\tau\in\{-1,1\}^N.
\end{align}
Let $X_N$ be a centered Gaussian Hamiltonian with covariance
\begin{align}
 \E X_N(\sigma)X_N(\tau)
 &=N\xi(R(\sigma,\tau)),\\
 \xi(x)
 &=\sum_{k\ge1}\sum_{s_1,\ldots,s_k=1}^S
   \beta_{s_1,\ldots,s_k}^{\,2}
   x_{s_1}\cdots x_{s_k},
 \qquad x\in\R^S.
\end{align}
Assume that the series converges absolutely on a neighborhood of $[-1,1]^S$. We use the corrected pressure
\begin{align}
 p_N^{\rm SG}
 =\frac1N\E\log\left[
   2^{-N}\sum_{\sigma\in\{-1,1\}^N}
   \exp\left\{
      X_N(\sigma)-\frac N2\xi(\boldsymbol\lambda_N)
   \right\}\right].
\end{align}
With the same normalized counting measure, removing the deterministic correction adds $\xi(\boldsymbol\lambda_N)/2$ to this pressure.

Use the cascade $(\nu_\gamma)$ of Section~\ref{sec:main-sphere} and its common-ancestry level $L(\gamma,\gamma')$.

For vector covariance profiles, define
\begin{align}
 \mathcal K_M^{(S)}
 &=\left\{
    p=(p_\ell)_{\ell=1}^r\in(\R^S)^r:
    0\le p_1^s\le\cdots\le p_r^s\le M,\quad s\le S
   \right\},\\
 \langle p,q\rangle_r
 &=\frac1r\sum_{\ell=1}^r p_\ell\cdot q_\ell,
 &\xi_r(q)
 &=\frac1r\sum_{\ell=1}^r\xi(q_\ell).
\end{align}
The superscript records the number of components of each profile. In particular, $\mathcal K_M^{(1)}=\mathcal K_M$ as in Section~\ref{sec:main-sphere}.

Let the Gaussian comparison fields be independent of the cascade weights and have covariance
\begin{align}
 \E z_{i,\gamma}^s(p)z_{j,\gamma'}^{s'}(p)
 =\delta_{ij}\delta_{ss'}p_{L(\gamma,\gamma')}^s.
\end{align}
The corresponding one-body pressure is
\begin{align}
 \Gamma^{\rm SG}_{N,r}(p)
 &=\frac1N\E\log\sum_\gamma\nu_\gamma
   2^{-N}\sum_{\sigma\in\{-1,1\}^N}
   \exp\left\{
      \sum_{s=1}^S\sum_{i\in I_s}
      z_{i,\gamma}^s(p)\sigma_i
   \right\}
   -\frac12\sum_{s=1}^S\lambda_{s,N}p_r^s.
\end{align}
This is the pressure at the end of the interpolation, where the original interaction has been replaced by the Gaussian comparison fields.

\begin{thm}[Gaussian upper bound]
\label{thm:main-sg}
No convexity of the covariance is required. Set
\begin{align*}
 B_\xi
 &=\sup_{x\in[0,1]^S}\|\nabla\xi(x)\|_\infty,
 &M_\xi
 &=\sup_{x\in[-1,1]^S}\|D^2\xi(x)\|_{\rm op}.
\end{align*}
For every fixed $r\ge2$ and $M>B_\xi$,
\begin{align}
 \limsup_{N\to\infty}
 \left[
 p_N^{\rm SG}
 -\inf_{q\in\mathcal K_1^{(S)}}
  \sup_{p\in\mathcal K_M^{(S)}}
  \left\{
   \Gamma^{\rm SG}_{N,r}(p)
   +\frac12\langle p,q\rangle_r
   -\frac12\xi_r(q)
  \right\}
 \right]
 \le\frac{3M_\xi}{r}.
\end{align}
The passage from finite profiles to bounded nondecreasing paths is given in Appendix~\ref{sec:path-completion}.
\end{thm}

\subsection{Cascade enrichment and estimates at contact points}
\label{sec:shared-contacts}
We use the model and notation of Appendix~\ref{app:sg-model}, fixing $r\ge2$ and $M>0$, and abbreviate
\begin{align*}
 p_N:=p_N^{\rm SG},
 \qquad
 \Gamma_{N,r}:=\Gamma_{N,r}^{\rm SG}.
\end{align*}
The field covariance profiles belong to $\mathcal K_M^{(S)}$; $\mathcal K_M=\mathcal K_M^{(1)}$ retains its scalar meaning. We use the pairing and normalization of $\xi_r$ defined in Appendix~\ref{app:sg-model}.

\paragraph{Cascade fields and enriched pressure.}
Let $(\nu_\gamma)_{\gamma\in\mathbb N^{r-1}}$ be a Ruelle probability cascade with mass parameters $a_j=j/r$, for $1\le j<r$. Write $\gamma|_k$ for the prefix of length $k$, with $\gamma|_0=\varnothing$, and put
\begin{align*}
 L(\gamma,\gamma')
 &=1+\max\{0\le k\le r-1:\gamma|_k=\gamma'|_k\}.
\end{align*}
For $p\in\mathcal K_M^{(S)}$, set $p_0^s=0$ and realize the site fields as
\begin{align}
 z_{i,\gamma}^s(p)
 &=\sum_{\ell=1}^r\sqrt{p_\ell^s-p_{\ell-1}^s}\,
       \eta_{i,\gamma|_{\ell-1}}^{s,\ell},
 & i&\in I_s,\nonumber\\
 \E z_{i,\gamma}^s(p)z_{j,\gamma'}^{s'}(p)
 &=\delta_{ij}\delta_{ss'}p_{L(\gamma,\gamma')}^s.
 \label{eq:sg-cascade-fields}
\end{align}
The variables $\eta$ are independent standard Gaussians, independent of $X_N$ and of the cascade. Define
\begin{align}
 \mathcal H_{N,r}(t,p;\sigma,\gamma)
 &=\sqrt{1-t}\,X_N(\sigma)
   +\sum_s\sum_{i\in I_s}z_{i,\gamma}^s(p)\sigma_i -\frac N2\left[(1-t)\xi(\boldsymbol\lambda_N)
              +\sum_s\lambda_{s,N}p_r^s\right],
 \label{eq:sg-enriched-exponent}\\
 F_{N,r}(t,p)
 &=\frac1N\E\log\left[
       \sum_\gamma\nu_\gamma\,2^{-N}\sum_\sigma
          e^{\mathcal H_{N,r}(t,p;\sigma,\gamma)}\right].
 \label{eq:sg-enriched-pressure}
\end{align}
The interpolation endpoints are
\begin{align}
 F_{N,r}(0,0)=p_N,
 \qquad
 F_{N,r}(1,p)=\Gamma_{N,r}(p).
 \label{eq:sg-enriched-endpoints}
\end{align}

\paragraph{Perturbations.}
For replicas $(\sigma^a,\gamma^a)$, write $R_{ab}=R(\sigma^a,\sigma^b)$, $L_{ab}=L(\gamma^a,\gamma^b)$ and $T_{ab}=L_{ab}/r$. Normalize the species overlaps by $\widehat R_{ab,s}=R_{ab,s}/\lambda_{s,N}$. Enumerate the pairs $(b_j,\mathbf k_j)\in\mathbb N_0\times\mathbb N_0^S$ with $b_j+|\mathbf k_j|\ge1$, and set
\begin{align}
 C_j(a,b)
 &=T_{ab}^{\,b_j}\prod_s\widehat R_{ab,s}^{\,k_{j,s}},
 & c_j&=2^{-j}.
 \label{eq:sg-perturbation-kernels}
\end{align}
These are positive semidefinite kernels with unit diagonal and absolute value at most one. Let $g_{N,j}(\sigma,\gamma)$ be independent centered Gaussian processes with covariances $C_j$, independent of the other disorder. The deterministic weights $c_j$ make the perturbations square summable: $\sum_jc_j^2<\infty$. Thus increasing the number of probes does not increase the variance beyond a fixed multiple of $s_N^2$, while every fixed probe keeps a positive coefficient.

For a finite number $J$ of probes, put
\begin{align}
 D_J&=[1/2,3/2]^J,
 & \varepsilon_N&=\frac{s_N^2}{N},\nonumber\\
 \mathcal H_{N,r}^{x}(t,p;\sigma,\gamma)
 &=\mathcal H_{N,r}(t,p;\sigma,\gamma)
     +s_N\sum_{j=1}^Jc_jx_jg_{N,j}(\sigma,\gamma),
 \label{eq:sg-perturbed-exponent}\\
 Z_N(t,p,x)
 &=\sum_\gamma\nu_\gamma\,2^{-N}\sum_\sigma
       e^{\mathcal H_{N,r}^{x}(t,p;\sigma,\gamma)},\nonumber\\
 \varphi_N(t,p,x)&=\frac1N\log Z_N(t,p,x),
 & \Phi_N(t,p,x)&=\E\varphi_N(t,p,x).
 \label{eq:sg-perturbed-pressure}
\end{align}
The perturbation is linear in $x$, and we add no diagonal variance correction for it. Consequently both pressures in~\eqref{eq:sg-perturbed-pressure} are convex in $x$. Comparing the perturbed pressure~\eqref{eq:sg-perturbed-pressure} with the unperturbed pressure~\eqref{eq:sg-enriched-pressure}, Gaussian interpolation gives
\begin{align}
 0\le\Phi_N(t,p,x)-F_{N,r}(t,p)
 \le C\varepsilon_N,
 \label{eq:sg-perturbation-error}
\end{align}
uniformly in $t,p,x$, with $C$ independent of $J$. All Gibbs brackets below refer to the perturbed measure defined by $Z_N$.

Appendix~\ref{app:concentration} proves the concentration estimate
\begin{align}
 v_N
 &:=\sup_{\substack{t\in[0,1],\,p\in\mathcal K_M^{(S)}\\x\in D_J}}
       \E\left|\log Z_N(t,p,x)-\E\log Z_N(t,p,x)\right|
 \le C_{r,M,\xi,J}\sqrt{N+s_N^2}.
 \label{eq:sg-pressure-concentration}
\end{align}
We choose the perturbation scale so that
\begin{align}
 s_N\longrightarrow\infty,
 \qquad
 \frac{v_N+1}{s_N^2}\longrightarrow0,
 \qquad
 \varepsilon_N\longrightarrow0.
 \label{eq:contact-scales}
\end{align}
For example, $s_N=N^{1/3}$ satisfies these conditions.

\paragraph{Cascade invariance and ordered overlap means.}
We recall the cascade facts needed here and in the network proof. The same representation is used in Appendix~B of the Shcherbina--Tirozzi companion~\cite{CCMST26}. Condition on the disorder common to all leaves. Each leaf partition function is then a positive function of independent marks along its ancestral line. Reweighting the cascade by these partition functions preserves the distribution of its weights, up to a relabelling that preserves ancestry; the marks acquire the corresponding nested exponential tilts~\cite[Section~3]{PanchenkoTalagrand07}\cite[Theorems~4.3--4.4]{Pan13}. In particular, the entire array $(L_{ab})$ retains its canonical cascade law after disorder averaging, and
\begin{align}
 \E\langle\mathbf1_{\{L_{12}=\ell\}}\rangle_{t,p,x}
 &=\frac1r,
 &1&\le\ell\le r.
 \label{eq:sg-level-law}
\end{align}
This applies to the perturbations above: each factor $T_{ab}^{b_j}$ is a hierarchical covariance with nonnegative increments, so the probe can be realized by independent Gaussian spin-process marks at the vertices. When $b_j=0$, its mark is common to every leaf and is included in the common disorder.

Define the conditional overlap means under the joint disorder--replica law by
\begin{align}
 m_{N,\ell}^{s,x}(t,p)
 &:=r\,\E\langle R_{12,s}\mathbf1_{\{L_{12}=\ell\}}\rangle_{t,p,x}.
 \label{eq:sg-conditional-means}
\end{align}
Their ordering is the standard cascade gradient monotonicity~\cite[Proposition~14.3.2]{Tala_vol2}\cite[Lemma~2.4]{Mou21}. To see its probabilistic meaning, sample a single ancestral line under the tilted mark law, followed by a spin from its leaf Gibbs measure. Let $\mathcal F_\ell$ contain the common disorder and the marks through depth $\ell-1$, and set $b_{i,\ell}=\mathbf E_{\mathrm{tilt}}[\sigma_i\mid\mathcal F_\ell]$. These conditional means form a Doob martingale. Here $\mathbf E_{\mathrm{tilt}}$ includes the original law of the common disorder and the tilted law of the remaining marks. Conditional independence of the two branches after they split gives
\begin{align}
 m_{N,\ell}^{s,x}(t,p)
 &=\frac1N\sum_{i\in I_s}\mathbf E_{\mathrm{tilt}}b_{i,\ell}^2,
 \nonumber\\
 0\le m_{N,1}^{s,x}(t,p)
 &\le\cdots\le m_{N,r}^{s,x}(t,p)\le\lambda_{s,N}.
 \label{eq:shared-mean-order}
\end{align}
The inequalities follow from conditional Jensen.

\paragraph{Contact points.}
Let $A\ge6$ be a fixed penalty coefficient, and define
\begin{align}
 G_N(t,p,x)
 &=\Phi_N(t,p,x)-A\varepsilon_N\|x-\mathbf1\|^2,
 \nonumber\\
 H(t,p)&=\max_{x\in D_J}G_N(t,p,x),
 &\Omega_N(t,p)&=\operatorname*{argmax}_{x\in D_J}G_N(t,p,x).
 \label{eq:sg-contact-definition}
\end{align}
A \emph{contact point} at $(t,p)$ is a perturbation-amplitude vector $x\in\Omega_N(t,p)$: it maximizes the pressure after subtraction of the quadratic penalty. Equivalently, a quadratic function touches $\Phi_N(t,p,\cdot)$ from above at $x$. This is the contact-point argument of~\cite[Section~4]{Mou21}, written for our positive-pressure convention. We use it to obtain estimates at every contact visited by the adaptive interpolation.

The contact set is nonempty and compact. Gaussian integration by parts gives
\begin{align}
 \partial_{x_j}\Phi_N(t,p,x)
 &=\varepsilon_Nc_j^2x_j
       \bigl(1-\E\langle C_j(1,2)\rangle_{t,p,x}\bigr),
 \nonumber\\
 |\partial_{x_j}\Phi_N(t,p,x)|
 &\le3\varepsilon_Nc_j^2.
 \label{eq:sg-amplitude-derivative}
\end{align}
At either face of $D_J$ the derivative of $G_N$ points inward. Thus every contact lies in the interior, and in particular
\begin{align}
 \partial_{x_j}\Phi_N(t,p,x)
 &=2A\varepsilon_N(x_j-1),
 &|x_j-1|&\le\frac{3c_j^2}{2A}\le\frac14.
 \label{eq:contact-stationarity}
\end{align}
Maximality also gives, for every $y\in D_J$,
\begin{align}
 \Phi_N(t,p,y)
 &\le\Phi_N(t,p,x)
   +2A\varepsilon_N(x-\mathbf1)\cdot(y-x)
   +A\varepsilon_N\|y-x\|^2.
 \label{eq:contact-touching}
\end{align}
This is the touching quadratic just described. Together with convexity, it implies the curvature bound
\begin{align}
 0\preceq D_x^2\Phi_N(t,p,x)\preceq2A\varepsilon_N I,
 \qquad x\in\Omega_N(t,p).
 \label{eq:sg-contact-curvature}
\end{align}

Let $\Delta_{N,n,j}$ be the Ghirlanda--Guerra defect defined in~\eqref{eq:defect-app}. The fluctuation argument in Appendix~\ref{app:GG}, with penalty coefficient $A$, combines~\eqref{eq:sg-pressure-concentration} and~\eqref{eq:sg-contact-curvature} to give
\begin{align}
 \sup_{\substack{t\in[0,1],\,p\in\mathcal K_M^{(S)}\\x\in\Omega_N(t,p)}}
 \Delta_{N,n,j}(t,p,x)
 &\le\frac{C}{nc_j^2}
   \left[\frac{\sqrt A}{s_N}
         +\frac{\sqrt{A(v_N+1)}}{s_N}\right]
 \longrightarrow0,
 \qquad j\le J.
 \label{eq:contact-GG}
\end{align}
The depth, covariance cutoff, probe family and penalty coefficient remain fixed while $N$ tends to infinity. The estimate is uniform over all contacts, so it applies to contacts chosen during the interpolation.

\paragraph{Conditional overlap concentration.}
We use the approximate synchronization theorem and its conditional-variance estimate~\cite[Theorem~5.3 and Proposition~5.5]{Mou21}, recalled in Appendix~\ref{app:synchronization}. For each accuracy $\eta>0$, only finitely many Ghirlanda--Guerra tests are required. Choose $J\ge J_\eta$ to include those tests. By~\eqref{eq:contact-GG}, their defects satisfy~\eqref{eq:sync-GG-condition} at every contact once $N$ is large enough. Hence, with
\begin{align}
 \mathcal V_{N,r}(t,p,x)
 &:=\E\left\langle
       \|R_{12}-m_{N,L_{12}}^x(t,p)\|^2
     \right\rangle_{t,p,x},
 \nonumber\\
 \sup_{\substack{t\in[0,1],\,p\in\mathcal K_M^{(S)}\\x\in\Omega_N(t,p)}}
 \mathcal V_{N,r}(t,p,x)
 &\le\frac{12}{r}+\eta r^3.
 \label{eq:sg-contact-variance}
\end{align}
The means in this estimate can vary with the cascade level; the estimate does not impose replica symmetry.

Define the error in replacing the nonlinear overlap term by its conditional means as
\begin{align}
 \mathcal D_{N,r}(t,p,x)
 &:=\E\langle\xi(R_{12})\rangle_{t,p,x}
                  -\xi_r\bigl(m_N^x(t,p)\bigr).
 \label{eq:sg-replacement-error}
\end{align}
Taylor expansion at each conditional mean cancels the linear term. Therefore, with $M_\xi$ as in Theorem~\ref{thm:main-sg},
\begin{align}
 |\mathcal D_{N,r}(t,p,x)|
 &\le\frac{M_\xi}{2}\mathcal V_{N,r}(t,p,x).
 \label{eq:sg-taylor-replacement}
\end{align}
We first take $N\to\infty$ with a finite probe family chosen for the desired accuracy, then improve that accuracy, and finally let $r\to\infty$.

\subsection{The discrete contact sum rule}

For fixed $N,r,M,J,A$, abbreviate $G=G_N$ and $\Omega=\Omega_N$. During each interpolation step we keep the contact fixed. At the next endpoint, maximizing again gives a nonnegative gain. Keeping these gains in the telescoping identity is what determines the direction of the bound.

\paragraph{Derivatives and endpoint errors.}
If a parameter $\theta$ varies a Gaussian covariance $\mathcal C_\theta$ together with its diagonal correction $-\mathcal C_\theta(1,1)/2$, Gaussian integration by parts gives
\begin{align}
 \partial_\theta\Phi_N
 &=-\frac1{2N}\E\langle\partial_\theta\mathcal C_\theta(1,2)\rangle.
 \label{eq:corrected-Gaussian-derivative}
\end{align}
The perturbation is held fixed when applying this identity to $t$ and $p$. Applying the above identity, and using~\eqref{eq:sg-level-law} and~\eqref{eq:sg-conditional-means}, we obtain
\begin{align}
 \partial_t\Phi_N(t,p,x)
 &=\frac12\E\langle\xi(R_{12})\rangle_{t,p,x},
 &\partial_{p_\ell^s}\Phi_N(t,p,x)
 &=-\frac1{2r}m_{N,\ell}^{s,x}(t,p).
 \label{eq:sum-rule-derivatives}
\end{align}
At the boundary these formulas are understood by continuous extension, or along admissible directions. At fixed system size, the derivatives and the conditional means are continuous on the compact parameter domain.

Set $e_N(t,p)=H(t,p)-F_{N,r}(t,p)$. The competitor $x=\mathbf1$ and~\eqref{eq:sg-perturbation-error} give
\begin{align}
 0\le e_N(t,p)&\le C\varepsilon_N,\nonumber\\
 H(0,0)&=p_N+e_N(0,0),
 &H(1,p)&=\Gamma_{N,r}(p)+e_N(1,p).
 \label{eq:discrete-endpoint-error}
\end{align}

\paragraph{Euler steps and changes of contact.}
Let $h=1/n$ and $t_k=kh$. Starting at $p_0=0$, choose successively
\begin{align}
 x_k&\in\Omega(t_k,p_k),
 &m_k&=m_N^{x_k}(t_k,p_k),\nonumber\\
 v_k&\in\mathcal K_M^{(S)},
 &p_{k+1}&=p_k+hv_k,
 \qquad 0\le k<n.
 \label{eq:discrete-contact-path}
\end{align}
Every state stays in the covariance domain, since $p_k\in t_k\mathcal K_M^{(S)}$. The contact may be chosen independently at each step; continuity of these choices is not required. Define
\begin{align}
 J_k
 &:=H(t_{k+1},p_{k+1})-G(t_{k+1},p_{k+1},x_k)\ge0,
 &\mathcal J_h&:=\sum_{k=0}^{n-1}J_k.
 \label{eq:discrete-switching-gains}
\end{align}
The gain $J_k$ is positive because of the definition of $H$ as a $\max$, and it is the increase obtained by maximizing at the new state instead of retaining the old contact. Since $x_k$ is a contact at the left endpoint,
\begin{align}
 H(t_{k+1},p_{k+1})-H(t_k,p_k)
 &=G(t_{k+1},p_{k+1},x_k)-G(t_k,p_k,x_k)+J_k.
 \label{eq:discrete-envelope-increment}
\end{align}

Write $D_k=\mathcal D_{N,r}(t_k,p_k,x_k)$. The first-order expansion at fixed $x_k$ is
\begin{align}
 G(t_{k+1},p_{k+1},x_k)-G(t_k,p_k,x_k)
 &=\frac h2\left[
      \xi_r(m_k)-\langle v_k,m_k\rangle_r+D_k
    \right]+E_k.
 \label{eq:discrete-frozen-expansion}
\end{align}
Here $E_k$ is the remainder in the first-order expansion along the segment from $(t_k,p_k)$ to $(t_{k+1},p_{k+1})$, with $x_k$ held fixed. Since the penalty is independent of $t$ and $p$, the fundamental theorem of calculus gives the exact expression
\begin{align*}
 E_k
 &=\int_0^h
   \Bigl[
     \partial_t\Phi_N(t_k+\tau,p_k+\tau v_k,x_k)
     -\partial_t\Phi_N(t_k,p_k,x_k)
   \Bigr]\,d\tau\\
 &\quad+\sum_{\ell=1}^r\sum_{s=1}^S v_{k,\ell}^s
   \int_0^h
   \Bigl[
     \partial_{p_\ell^s}\Phi_N(t_k+\tau,p_k+\tau v_k,x_k)
     -\partial_{p_\ell^s}\Phi_N(t_k,p_k,x_k)
   \Bigr]\,d\tau.
\end{align*}
Thus $E_k$ measures the variation of the pressure derivatives during a single Euler step. The velocities belong to the bounded set $\mathcal K_M^{(S)}$, so each segment has length at most a fixed constant times $h$. Uniform continuity of the derivatives on the compact parameter domain therefore gives a common modulus $\omega_N(h)\xrightarrow[]{h\to0}0$ such that $|E_k|\le h\,\omega_N(h)$. Here $h$ is approaching $0$ before $N\to\infty$. In fact, this remainder does depend on $N$. There are $n=1/h$ steps, and consequently
\begin{align}
 \sum_{k=0}^{n-1}|E_k|
 \le nh\,\omega_N(h)
 =\omega_N(h)
 \longrightarrow0
 \qquad\text{as }h\downarrow0.
 \label{eq:discrete-expansion-error}
\end{align}
The modulus is uniform over all the discrete paths, with $N,r,M,J,A$ fixed. The contact $x_k$ stays fixed within each step, so the estimate applies regardless of how the contacts change between successive steps.

Summing~\eqref{eq:discrete-envelope-increment} gives the discrete contact sum rule
\begin{align}
 p_N
 &=\Gamma_{N,r}(p_n)
   +\frac h2\sum_{k=0}^{n-1}
        \left[\langle v_k,m_k\rangle_r-\xi_r(m_k)\right]
   -\mathcal J_h+\mathcal R_{N,r}^{(h)}.
 \label{eq:discrete-pressure-sum-rule}
\end{align}
Its remainder is
\begin{align}
 \mathcal R_{N,r}^{(h)}
 &=e_N(1,p_n)-e_N(0,0)
       -\frac h2\sum_{k=0}^{n-1}D_k-\sum_{k=0}^{n-1}E_k,
 \nonumber\\
 |\mathcal R_{N,r}^{(h)}|
 &\le C\varepsilon_N+\frac12\delta_{N,r}+\omega_N(h),
 \quad
 \delta_{N,r}
 :=\sup_{\substack{t\in[0,1],\,p\in\mathcal K_M^{(S)}\\x\in\Omega(t,p)}}
         |\mathcal D_{N,r}(t,p,x)|.
 \label{eq:discrete-pressure-remainder}
\end{align}
In particular, after choosing the probe family for accuracy $\eta$, estimates~\eqref{eq:sg-contact-variance} and~\eqref{eq:sg-taylor-replacement} give, for all sufficiently large $N$,
\begin{align}
 |\mathcal R_{N,r}^{(h)}|
 &\le C\varepsilon_N
       +\frac{M_\xi}{4}\left(\frac{12}{r}+\eta r^3\right)
       +\omega_N(h).
 \label{eq:discrete-concentration-remainder}
\end{align}
We take the mesh limit $h\downarrow0$ first, with $N,r,M,J,A$ fixed. This removes $\omega_N(h)$ without requiring a modulus of continuity uniform in $N$. We then let $N\to\infty$, keeping the cascade depth and the probe family chosen for accuracy $\eta$ fixed. Finally, letting $\eta\downarrow0$ leaves a remainder bounded by $3M_\xi/r$, which vanishes as $r\to\infty$.

The switching gains enter~\eqref{eq:discrete-pressure-sum-rule} with a minus sign. They can therefore be discarded in an upper bound.

\subsection{Secant velocities and the upper bound}

Fix $q\in\mathcal K_1^{(S)}$. We choose the covariance increment so that the nonlinear term in the sum rule cancels exactly. For an ordered profile $m$, put
\begin{align}
 S_q(m)_\ell
 &:=\int_0^1\nabla\xi\bigl(q_\ell+\theta(m_\ell-q_\ell)\bigr)\,d\theta,
 \nonumber\\
 V_q(t,p,x)&:=S_q\bigl(m_N^x(t,p)\bigr).
 \label{eq:sg-secant-velocity}
\end{align}
The fundamental theorem of calculus gives
\begin{align}
 S_q(m)_\ell\cdot(m_\ell-q_\ell)
 &=\xi(m_\ell)-\xi(q_\ell),\nonumber\\
 \langle S_q(m),m-q\rangle_r
 &=\xi_r(m)-\xi_r(q).
 \label{eq:discrete-secant-identity}
\end{align}

By~\eqref{eq:shared-mean-order}, both $m_N^x$ and $q$ are ordered profiles in $[0,1]^S$. The nonnegative coefficients in the covariance expansion make every component of $\nabla\xi$ nonnegative and coordinatewise nondecreasing there. Thus the secant velocity is ordered and satisfies
\begin{align}
 0\le V_q(t,p,x)_1^s
 &\le\cdots\le V_q(t,p,x)_r^s\le B_\xi,
 &B_\xi&:=\sup_{z\in[0,1]^S}\|\nabla\xi(z)\|_\infty.
 \label{eq:sg-secant-order}
\end{align}
This uses coordinatewise monotonicity of the gradient, which follows from the covariance expansion; joint convexity of $\xi$ is not needed.

Take $M>B_\xi$ and choose the Euler steps in~\eqref{eq:discrete-contact-path} by
\begin{align}
 p_0&=0,
 &x_k&\in\Omega(t_k,p_k),\nonumber\\
 v_k&=V_q(t_k,p_k,x_k),
 &p_{k+1}&=p_k+hv_k.
 \label{eq:upper-discrete-recursion}
\end{align}
The recursion is well defined: once $p_k$ is known, a contact exists, and~\eqref{eq:sg-secant-order} gives an admissible next increment. The secant identity then yields
\begin{align}
 \frac h2\sum_{k=0}^{n-1}
     \left[\langle v_k,m_k\rangle_r-\xi_r(m_k)\right]
 &=\frac12\langle p_n,q\rangle_r-\frac12\xi_r(q).
 \label{eq:sg-secant-cancellation}
\end{align}
Consequently the sum rule becomes
\begin{align}
 p_N
 &=\Gamma_{N,r}(p_n)+\frac12\langle p_n,q\rangle_r
       -\frac12\xi_r(q)-\mathcal J_h+\mathcal R_{N,r}^{(h)}.
 \label{eq:discrete-secant-pressure}
\end{align}

Since $p_n\in\mathcal K_M^{(S)}$,
\begin{align}
 \Gamma_{N,r}(p_n)+\frac12\langle p_n,q\rangle_r
 &\le\sup_{p\in\mathcal K_M^{(S)}}
          \left\{\Gamma_{N,r}(p)+\frac12\langle p,q\rangle_r\right\}.
 \label{eq:discrete-Fenchel}
\end{align}
Using this inequality and $\mathcal J_h\ge0$, then letting $h\downarrow0$ with the other parameters fixed, gives
\begin{align}
 p_N
 &\le\sup_{p\in\mathcal K_M^{(S)}}
       \left\{\Gamma_{N,r}(p)+\frac12\langle p,q\rangle_r
                             -\frac12\xi_r(q)\right\}
       +C\varepsilon_N+\frac12\delta_{N,r}.
 \label{eq:discrete-upper-bound}
\end{align}
The mesh limit is taken first, so no estimate on $\omega_N(h)$ uniform in $N$ is required. The error is uniform in the trial profile $q$. We can therefore take the infimum over $q\in\mathcal K_1^{(S)}$, then let $N\to\infty$ and improve the synchronization accuracy at fixed $r$. This proves
\begin{align}
 \limsup_{N\to\infty}\Bigg[
 p_N-\inf_{q\in\mathcal K_1^{(S)}}\sup_{p\in\mathcal K_M^{(S)}}
       \left\{\Gamma_{N,r}(p)+\frac12\langle p,q\rangle_r
                             -\frac12\xi_r(q)\right\}
 \Bigg]
 &\le\frac{3M_\xi}{r},
 \label{eq:sg-upper-bound-conclusion}
\end{align}
as asserted in Theorem~\ref{thm:main-sg}. The passage to monotone paths is treated in Appendix~\ref{sec:path-completion}.

\subsection{The continuous path and its contact measures}

The upper bound already follows from the discrete sum rule. We now describe the continuous object obtained from the same construction, including the information carried by the switching gains. Keep $N,r,M,J,A,q$ fixed. Continuity of $G$ and compactness of $D_J$ imply that $H$ is continuous and that $\Omega$ has nonempty compact values and a closed graph.

On each grid interval, define
\begin{align}
 p_h(t)&=p_k+(t-t_k)v_k,
 &x_h(t)&=x_k,\nonumber\\
 \Pi_h(dt,dx)&=dt\,\delta_{x_h(t)}(dx),
 &&t_k\le t<t_{k+1},
 \label{eq:sg-Euler-interpolants}
\end{align}
with $p_h(1)=p_n$. The paths are uniformly Lipschitz and stay in the compact covariance domain. Along a subsequence, compactness gives
\begin{align}
 p_h&\longrightarrow p
       \quad\text{uniformly on }[0,1],
 &\Pi_h&\rightharpoonup\Pi.
 \label{eq:Euler-contact-limit}
\end{align}
The time marginal of $\Pi$ is Lebesgue measure. Disintegrating it defines a measurable family of probability measures $\mu_t$ on $D_J$ such that
\begin{align}
 \Pi(dt,dx)&=dt\,\mu_t(dx).
 \label{eq:time-contact-bundle}
\end{align}
We call this the \emph{time-contact measure}. At each Euler step the contact condition holds at the left grid point, whose distance from $(t,p_h(t))$ is $O(h)$. The closed graph of $\Omega$ therefore implies
\begin{align}
 \mu_t\bigl(\Omega(t,p_t)\bigr)=1
 \quad\text{for almost every }t.
 \label{eq:sg-contact-support}
\end{align}
In particular, for every continuous $f$ on $[0,1]\times D_J$,
\begin{align*}
 \int f(t,x)\,\Pi(dt,dx)
 &=\int_0^1\int_{\Omega(t,p_t)}f(t,x)\,\mu_t(dx)\,dt.
\end{align*}

Continuity of $V_q$ allows passage to the limit in the Euler recursion. The resulting Lipschitz path satisfies
\begin{align}
 p_0&=0,
 &\dot p_t
 &=\int_{\Omega(t,p_t)}
       S_q\bigl(m_N^x(t,p_t)\bigr)\,\mu_t(dx)
 \quad\text{for almost every }t.
 \label{eq:Euler-selected-dynamics}
\end{align}
The path and contact measures are obtained from the same subsequence. Although each discrete step uses one contact, its limit may mix several contacts. In the language of control theory, $\Pi$ is a Young measure, or relaxed control, and the path solves the convexified differential inclusion in which $\dot p_t$ belongs to the convex hull of the secant velocities at the contacts of $(t,p_t)$; see~\cite{AubinCellina84}. The limit is taken at fixed system size, and no uniqueness is asserted.

\paragraph{The identity retained from the switching gains.}
Let $\mathcal J_h(t)$ interpolate linearly the accumulated gains
\begin{align*}
 \mathcal J_h(t_k)&=\sum_{j=0}^{k-1}J_j.
\end{align*}
The derivative bounds for $G$ in $(t,p)$ also give a Lipschitz bound for $H$. Hence $0\le J_k\le C_Nh$, and, after further extraction, $\mathcal J_h$ converges uniformly to a Lipschitz, nondecreasing function $\mathcal J$ with $\mathcal J(0)=0$.

Sum~\eqref{eq:discrete-envelope-increment} and use~\eqref{eq:discrete-secant-identity}. The Taylor remainders vanish by~\eqref{eq:discrete-expansion-error}, while continuity of $\mathcal D_{N,r}$ gives convergence of the replacement terms. Passing to the limit yields, almost everywhere in time,
\begin{align}
 \frac d{dt}H(t,p_t)
    +\frac12\langle\dot p_t,q\rangle_r-\frac12\xi_r(q)
 &=\frac12\int_{\Omega(t,p_t)}
       \mathcal D_{N,r}(t,p_t,x)\,\mu_t(dx)
       +\dot{\mathcal J}(t),\nonumber\\
 \dot{\mathcal J}(t)&\ge0.
 \label{eq:Euler-selected-envelope}
\end{align}
The sign of the last term is inherited from the discrete maximizations.

\begin{remark}[The limiting gain as a covariance]
Let $(p,\mu)$ be any Lipschitz path and contact measures satisfying~\eqref{eq:Euler-selected-dynamics}, not necessarily obtained from the Euler construction, and define $\mathcal J$ through~\eqref{eq:Euler-selected-envelope}. For almost every $t$ and every $x\in\Omega(t,p_t)$, the function $s\mapsto H(s,p_s)-G(s,p_s,x)$ is nonnegative and vanishes at $s=t$, so its derivative vanishes there. Averaging over $\mu_t$ and using~\eqref{eq:discrete-secant-identity} gives, with $m^x=m_N^x(t,p_t)$,
\begin{align*}
 \dot{\mathcal J}(t)
 &=\frac14\iint
   \bigl\langle S_q(m^x)-S_q(m^{x'}),\,m^x-m^{x'}\bigr\rangle_r\,
   \mu_t(dx)\,\mu_t(dx').
\end{align*}
If $\xi$ is convex on $[0,1]^S$, in particular for a single species, the secant velocity is monotone and this quantity is nonnegative. For nonconvex $\xi$ the integrand has no sign, and the sign in~\eqref{eq:Euler-selected-envelope} comes from the Euler construction.
\end{remark}

\section{GG perturbations at contact points}
\label{app:GG}
We give the fluctuation calculation used in~\eqref{eq:contact-GG}. The general construction and Gaussian integration-by-parts argument are standard~\cite{GhirlandaGuerra98,Pan13}; the contact curvature established in Appendix~\ref{sec:shared-contacts} supplies the uniform bounds needed here.

\paragraph{Thermal and disorder fluctuations.}
Fix $(t,p)$ and $x\in\Omega_N(t,p)$. Since
\begin{align}
 \partial_{x_j}\varphi_N
 &=\frac{s_Nc_j}{N}\langle g_{N,j}\rangle,\\
 \partial_{x_j}^2\Phi_N
 &=\varepsilon_Nc_j^2
   \E\left\langle
      (g_{N,j}-\langle g_{N,j}\rangle)^2
   \right\rangle,
\end{align}
the contact curvature bound implies
\begin{align}
 \E\left\langle
      (g_{N,j}-\langle g_{N,j}\rangle)^2
   \right\rangle
 \le\frac{2A}{c_j^2}.
 \label{eq:contact-thermal}
\end{align}

For $0<h\le1/4$, convexity of $\varphi_N$ and the touching inequality \eqref{eq:contact-touching} give
\begin{align}
 \E\left|\partial_{x_j}\varphi_N
                 -\partial_{x_j}\Phi_N\right|
 \le C\left(A\varepsilon_Nh+\frac{v_N}{Nh}\right).
\end{align}
Combining this with \eqref{eq:contact-thermal},
\begin{align}
 \frac1{s_N}\E\left\langle
   \left|g_{N,j}-\E\langle g_{N,j}\rangle\right|
 \right\rangle
 \le C_j\left[
    \frac{\sqrt A}{s_N}
    +Ah+\frac{v_N}{s_N^2h}\right].
 \label{eq:contact-self-averaging}
\end{align}
All these bounds are uniform over $(t,p)$ and their contact sets.

\paragraph{GG defects.}
For $n\ge2$, let $f$ be a bounded measurable function of $(R_{ab},L_{ab})_{a,b\le n}$, and define
\begin{align}
 \Delta_{N,n,j}(t,p,x)
 :=\sup_{\|f\|_\infty\le1}\left|
   \E\langle fC_j(1,n+1)\rangle
   -\frac1n\E\langle f\rangle\,\E\langle C_j(1,2)\rangle
   -\frac1n\sum_{a=2}^n\E\langle fC_j(1,a)\rangle
 \right|.
 \label{eq:defect-app}
\end{align}
Gaussian integration by parts, using $C_j(1,1)=1$, yields
\begin{align}
 \Delta_{N,n,j}(t,p,x)
 &\le\frac{1}{ns_Nc_jx_j}
   \E\left\langle
     \left|g_{N,j}-\E\langle g_{N,j}\rangle\right|
   \right\rangle.
\end{align}
Hence, for $j\le J$,
\begin{align}
 \sup_{\substack{t\in[0,1],\,p\in\mathcal K_M\\
 x\in\Omega_N(t,p)}}
 \Delta_{N,n,j}(t,p,x)
 &\le\frac{C_j}{n}
   \left[\frac{\sqrt A}{s_N}
         +Ah+\frac{v_N}{s_N^2h}\right].
\end{align}
Taking $h=\sqrt{(v_N+1)/(As_N^2)}$, admissible for large $N$, gives
\begin{align}
 \sup_{\substack{t\in[0,1],\,p\in{\mathcal K_M}\\
    x\in\Omega_N(t,p)}}
 \Delta_{N,n,j}(t,p,x)
 &\le\frac{C_j}{n}\left[
       \frac{\sqrt A}{s_N}
       +\frac{\sqrt{A(v_N+1)}}{s_N}\right]
 \longrightarrow0.
\end{align}
First keep $r,M,J,{A}$ fixed and let $N\to\infty$. The full family of probes is recovered by subsequently increasing $J$. If $A=A_N$ grows, the sufficient condition is $A_N(v_N+1)/s_N^2\to0$.

\section{Approximate synchronization}
\label{app:synchronization}

Put $T_{ab}=L_{ab}/r$. All laws and conditional expectations below refer to the joint disorder--replica law. For finite integers $J_0,n_0$, write
\begin{align}
 D_N^{J_0,n_0}(t,p,x)
 :=\max_{\substack{j\le J_0\\2\le n\le n_0}}
       \Delta_{N,n,j}(t,p,x).
\end{align}

We use the finitary synchronization theorem and conditional-variance estimate of~\cite[Theorem~5.3 and Proposition~5.5]{Mou21}. For every $\eta>0$, there exist $J_\eta,n_\eta<\infty$ and $\delta_\eta>0$ such that, when the perturbation contains the required probes,
\begin{align}
 D_N^{J_\eta,n_\eta}(t,p,x)\le\delta_\eta
 \label{eq:sync-GG-condition}
\end{align}
implies the estimate below simultaneously for all species. The tests required by the theorem are powers of rational linear combinations of $\widehat R_{12,s}$ and $T_{12}$. Expanding these powers gives finite linear combinations of our probe kernels, so their defects are controlled by~\eqref{eq:sync-GG-condition}, after adjusting $\delta_\eta$.

By RPC invariance, $L_{12}$ is uniform on $\{1,\ldots,r\}$. Its normalized levels have successive gaps $1/r$, and the conditional means of $\widehat R_{12,s}$ are $m_{N,\ell}^{s,x}(t,p)/\lambda_{s,N}$, with $m$ defined in~\eqref{eq:sg-conditional-means}. The imported conditional-variance estimate therefore gives
\begin{align}
 \E\left\langle
   \left(
     \widehat R_{12,s}
     -\frac{m_{N,L_{12}}^{s,x}(t,p)}{\lambda_{s,N}}
   \right)^2
 \right\rangle_{t,p,x}
 &\le\frac{12}{r}+\eta r^3.
\end{align}
Multiplying by $\lambda_{s,N}^2$ and summing over species yields
\begin{align}
 \mathcal V_{N,r}(t,p,x)
 &\le
 \left(\sum_s\lambda_{s,N}^2\right)
       \left(\frac{12}{r}+\eta r^3\right)
 \le\frac{12}{r}+\eta r^3.
 \label{eq:GG-conditional-concentration}
\end{align}

\section{Pressure concentration}
\label{app:concentration}

We follow the argument of~\cite[Appendix~B]{CCMST26}. All estimates are pointwise in the interpolation parameters, with constants uniform on the fixed parameter ranges.

\begin{lemma}[Pressure concentration]
\label{lem:shared-concentration}
For the perturbed Gaussian spin-glass and Poissonized network models, at fixed cascade depth, field cutoff, and finite probe family,
\begin{align}
 \operatorname{Var}(\log Z_N(t,p,x))
 &\le C(N+s_N^2),\\
 \sup_{t,p,x}\E\left|
      \log Z_N(t,p,x)-\E\log Z_N(t,p,x)\right|
 &\le C\sqrt{N+s_N^2}.
 \label{eq:pressure-concentration}
\end{align}
For the network model, the constant is independent of the deterministic reference probability measure on the sphere.
\end{lemma}

\begin{proof}
First separate the fluctuations of the cascade weights from those of the common disorder. Let $X_\gamma$ be the logarithm of the spin integral at leaf $\gamma$, and let $X_0$ be its nested logarithmic average over the nonroot Gaussian marks. Thus $X_0$ depends only on the disorder common to all leaves.

Write $w_\gamma$ for the unnormalized cascade weights and set
\begin{align*}
 W=\sum_\gamma w_\gamma,
 \qquad
 W'=\sum_\gamma w_\gamma e^{X_\gamma-X_0}.
\end{align*}
The marked-cascade identity~\cite[Theorems~4.3--4.4]{Pan13} gives
\begin{align}
 \log Z_N=X_0+\log W'-\log W.
 \label{eq:shared-cascade-fluctuation}
\end{align}
Conditional on the common disorder, $W'$ has the same law as $W$. Since $\log W$ has finite variance at fixed cascade depth~\cite[Chapter~2]{Pan13}, the logarithmic difference has conditional mean zero and second moment at most
\begin{align*}
 C_r:=4\operatorname{Var}(\log W)<\infty.
\end{align*}
Consequently,
\begin{align*}
 \operatorname{Var}(\log Z_N)
 \le \operatorname{Var}(X_0)+C_r.
\end{align*}

It remains to estimate the fluctuations of $X_0$. If $A_N$ bounds the Gaussian diagonal covariance of the exponent, its gradient in the common Gaussian variables has norm at most $\sqrt{A_N}$. Indeed, differentiation of the spin integral and each step of the cascade recursion gives a probability-weighted average of the Gaussian coefficient vectors. Gaussian Poincar\'e therefore contributes at most $A_N$ to the variance. In our two models,
\begin{align*}
 A_N&\le
 \begin{cases}
 N\left[\xi(\boldsymbol\lambda_N)
       +\sum_s\lambda_{s,N}p_r^s\right]+Cs_N^2,
       &\text{Gaussian spin glass},\\
 N\rho M+Cs_N^2,
       &\text{network model},
 \end{cases}
\end{align*}
so $A_N\le C(N+s_N^2)$ uniformly on the stated parameter ranges.

For the network model, the patterns give an additional contribution. Replacing one pattern changes every leaf logarithm, and hence $X_0$, by at most $2B_u$, where $B_u=\|u\|_\infty$. Adding one pattern changes it by at most $B_u$. Conditional on the pattern count, Efron--Stein controls the fluctuations of the independent patterns. The conditional mean is $B_u$-Lipschitz in the count, whose variance is at most $\alpha N$. These two contributions give
\begin{align*}
 \operatorname{Var}(X_0)
 \le A_N+3\alpha N B_u^2.
\end{align*}
For the Gaussian spin glass there is no pattern contribution. Combining the estimates proves the variance bound; Cauchy--Schwarz gives~\eqref{eq:pressure-concentration}. Every bound uses only the fixed spin norm and the parameter cutoffs, which proves the asserted uniformity.
\end{proof}

\section{The fresh-pattern comparison}
\label{app:fresh-pattern}
The following Gaussian comparison converts conditional overlap concentration into the quantitative one-pattern replacement used in Section~\ref{sec:network-proofs}.

\begin{lemma}[Fresh-pattern comparison]
\label{lem:pc-fresh-pattern}
Let $\langle\cdot\rangle$ be a random probability measure on $(\sigma,\alpha)\in\Sigma_{N,\rho}\times\mathbb N^{r-1}$ such that, under the disorder-averaged replica law, $(L_{ab})_{a,b\le n}$ has the canonical RPC law for every finite $n$. Let $g$ be an independent standard Gaussian vector. For every deterministic $q\in\mathcal K_\rho$,
\begin{align}
 \left|\E\log\left\langle
           e^{u(g\cdot\sigma/\sqrt N)}\right\rangle
                 -\Psi_{\rho,r}(q)\right|
 &\le C_u\,\E\langle|R_{12}-q_{L_{12}}|\rangle ,
 \quad C_u:=\frac12 L_u^2e^{2A_u}.
 \label{eq:pc-fresh-comparison}
\end{align}
The constant is independent of $N,r,q$ and of the random measure.
\end{lemma}

\begin{proof}
Sample $n$ independent replicas from the given random measure, independently of $g$, and put
\begin{align}
 f_n(y_1,\ldots,y_n)
 &:=\log\left(\frac1n\sum_{a=1}^ne^{u(y_a)}\right),
 &X_a&:=\frac{g\cdot\sigma^a}{\sqrt N}.
\end{align}
Conditionally on the replicas, $X$ is centered Gaussian with covariance $R_{ab}$ and diagonal $\rho$. On the same sampled tree construct an independent centered Gaussian vector $Y$ with
\begin{align}
 \E[Y_aY_b\mid (\sigma^c,\alpha^c)_{c\le n}]
 &=q_{L_{ab}}+(\rho-q_r)\mathbf1_{\{a=b\}}.
 \label{eq:pc-target-covariance}
\end{align}
This is positive semidefinite: one may take $Y_a=z_{\alpha^a}(q)+\sqrt{\rho-q_r}\,\xi_a$ with independent $\xi_a$. Thus $X$ and $Y$ have exactly the same diagonal covariances, including when sampled configurations coincide.

Writing $w_a=e^{u(y_a)}/\sum_ce^{u(y_c)}$, for $a\ne b$ we have
\begin{align}
 \partial_{y_a}\partial_{y_b}f_n(y)
 &=-w_aw_bu'(y_a)u'(y_b),
 &0\le w_a&\le\frac{e^{A_u}}n,\\
 |\partial_{y_a}\partial_{y_b}f_n(y)|
 &\le\frac{L_u^2e^{2A_u}}{n^2}.
 \label{eq:pc-offdiagonal-Hessian}
\end{align}
Interpolate $\sqrt sX+\sqrt{1-s}Y$ conditionally on the replicas. Gaussian differentiation, followed by averaging over the replicas, gives
\begin{align}
 |\E f_n(X)-\E f_n(Y)|
 &\le\frac{L_u^2e^{2A_u}}{2n^2}
       \sum_{a\ne b}\E\langle|R_{ab}-q_{L_{ab}}|\rangle\\
 &\le C_u\E\langle|R_{12}-q_{L_{12}}|\rangle.
 \label{eq:pc-finite-replica-comparison}
\end{align}
No diagonal second derivative is needed because the covariance difference on the diagonal is zero.

Conditionally on the original measure and $g$, the variables $e^{u(X_a)}$ are independent and identically distributed, bounded between $e^{\inf u}$ and $e^{\sup u}$. Their empirical average therefore converges to $\langle e^{u(g\cdot\sigma/\sqrt N)}\rangle$. Bounded convergence, or the elementary mean-square estimate for this empirical average, implies
\begin{align}
 \lim_{n\to\infty}\E f_n(X)
 &=\E\log\left\langle e^{u(g\cdot\sigma/\sqrt N)}\right\rangle.
\end{align}
For the target vector, its law depends on the sampled replicas only through $(L_{ab})$. By the assumed full RPC tree law, its averaged distribution is the same as when the $\alpha^a$ are sampled directly from an independent canonical cascade. Conditionally on that cascade and its field $z(q)$, the variables $e^{u(Y_a)}$ are then independent and identically distributed, and their mean is
\begin{align}
 \sum_\alpha\nu_\alpha\,
       \E_\xi e^{u(z_\alpha(q)+\sqrt{\rho-q_r}\xi)}.
\end{align}
The same bounded-convergence argument gives $\lim_n\E f_n(Y)=\Psi_{\rho,r}(q)$. Sending $n$ to infinity in \eqref{eq:pc-finite-replica-comparison} proves {\eqref{eq:pc-fresh-comparison}}.
\end{proof}

\section{From finite cascades to monotone paths}
\label{sec:path-completion}

Let $\Qcal_A$ be the set of nonnegative nondecreasing functions on $(0,1)$ bounded by $A$, identified up to equality almost everywhere. The vector version $\Qcal_A^{(S)}$ is defined componentwise. Equip these sets with the $L^1$ metric, using the sum of the component norms in the vector case. Embed a finite profile by taking its value $q_\ell$ on $((\ell-1)/r,\ell/r]$.

The finite recursion is consistent under refinement of partitions: inserting a breakpoint inside a constant part of a profile adds a zero Gaussian increment, whose recursion step is the identity. It is therefore enough to compare step paths on a common refinement. For the spherical network endpoint, the Gaussian derivative formula and $0\le m_\ell\le\rho$ give
\begin{align}
 |\Gamma_N^\pi(p)-\Gamma_N^\pi(p')|
 &\le\tfrac12\rho\|p-p'\|_{L^1},\\
 |\Psi_\rho^u(q)-\Psi_\rho^u(q')|
 &\le\tfrac12 L_u^2\|q-q'\|_{L^1}.
 \label{eq:path-Lipschitz}
\end{align}
The derivative and tree-law arguments apply also with nonuniform cascade masses, with the mass increment replacing $1/r$; this justifies the common-refinement comparison.

For the multispecies spin-glass endpoint, the corresponding bound follows from $0\le m_\ell^s\le\lambda_{s,N}$:
\begin{align}
 |\Gamma_N^{\rm SG}(p)-\Gamma_N^{\rm SG}(p')|
 &\le\frac12\sum_{s=1}^S\lambda_{s,N}
                       \|p^s-p'^s\|_{L^1}.
\end{align}
Since $\sum_s\lambda_{s,N}=1$, this estimate is uniform in $N$.

The pairing and $\int\xi(q)$ obey analogous Lipschitz bounds on the displayed compact ranges. Hence the scalar functionals extend uniquely from step paths to $\Qcal_M$ and $\Qcal_\rho$, respectively. The Gaussian spin-glass expression extends to $p\in\Qcal_M^{(S)}$ and $q\in\Qcal_1^{(S)}$.

For completeness, Helly's selection theorem states that a sequence of uniformly bounded monotone real functions has a subsequence converging at every continuity point of a monotone limit. Monotone functions have at most countably many discontinuities, so dominated convergence yields $L^1$ convergence. Thus $\Qcal_A$ is compact, as is its finite componentwise product. The uniform-grid block averages $q^{(r)}$ remain nondecreasing and satisfy
\begin{align}
 \|q-q^{(r)}\|_{L^1}\le A/r.
\end{align}
For vector paths this estimate holds componentwise, giving $SA/r$ for the sum norm. The analogous approximation holds for $p$.

Combining these estimates with~\eqref{eq:path-Lipschitz} and the bounds for the pairing and covariance term shows, uniformly in $N$, that replacing both paths by their block averages changes the complete variational expression by $O(r^{-1})$. Every uniform $r$-step profile is its own block average, so the same error bound holds after taking either order of infimum and supremum. The $O(r^{-1/2})$ pattern replacement error and the $O(r^{-1})$ Gaussian replacement error therefore vanish in the path-space limit. This establishes the functional-space versions of Theorems~\ref{thm:main-pc} and~\ref{thm:main-sg}.

For arbitrary $\pi_N$, this statement still involves the sequence of endpoints $\Gamma_N^\pi$. If that sequence converges pointwise on $\Qcal_M$, compactness and the uniform Lipschitz bound imply uniform convergence, so the limiting endpoint may be placed inside the variational bound. For the multispecies product Ising endpoint, the finite recursion factorizes over sites and this convergence follows directly from $\lambda_{s,N}\to\lambda_s$.

\section{Pattern counts, approximation, and labels}
\label{app:poissonization}
\paragraph{Removing Poissonization.}
Couple a Poisson variable $M_0$ with the deterministic count $m_N=\lfloor\alpha N\rfloor$ using the same infinite sequence of patterns. Every added or removed pattern changes $\log Z$ by at most $B_u$. Therefore
\begin{align}
 |p_N^{\mathrm{Pois}}-p_N^{\mathrm{fixed}}|
 &\le\frac{B_u}{N}\E|M_0-m_N|\\
 &\le B_u\left(\sqrt{\frac\alpha N}+\frac1N\right).
 \label{eq:pc-depoissonization}
\end{align}
Thus the asymptotic upper bound also applies to the usual model with a deterministic number of examples.

\paragraph{Bounded Lipschitz utilities.}
If $u$ is bounded and globally $L_u$-Lipschitz, convolve it with smooth compactly supported mollifiers. The resulting $u_\epsilon$ belong to $C_b^4$, satisfy $\|u_\epsilon-u\|_\infty\to0$, $\|u_\epsilon'\|_\infty\le L_u$ and $\operatorname{osc}(u_\epsilon)\le A_u$. The direct partition-function comparisons give
\begin{align}
 |p_N(u_\epsilon)-p_N(u)|
 &\le\alpha\|u_\epsilon-u\|_\infty,\\
 \sup_{q\in\mathcal K_\rho}
 |\Psi_{\rho,r}^{u_\epsilon}(q)-\Psi_{\rho,r}^{u}(q)|
 &\le\|u_\epsilon-u\|_\infty.
\end{align}
The cutoff $M>\alpha L_u^2$ and the comparison constant $C_u=L_u^2e^{2A_u}/2$ may be kept fixed. Applying the proved bound to $u_\epsilon$, then sending $\epsilon\downarrow0$, gives the same asymptotic upper bound for bounded Lipschitz $u$, without requiring a differentiable limiting utility.

\paragraph{Independent labels.}
One may also use independent identically distributed marks $Y_\mu$ and utilities $u_{Y_\mu}$, provided the preceding boundedness, Lipschitz and smoothness bounds are uniform in the mark. In \eqref{eq:pc-Psi}, average the entire one-pattern logarithm over the fresh mark $Y$. The comparison proof is applied conditionally on $Y$, and the negative gradient is the average of the ordered negative gradients for $u_Y$. Every preceding step remains valid.

\section{The lower bound on the enlarged overlap domain}
\label{app:enlarged-lower}
\paragraph{The lower bound.}
We record explicitly why enlarging $D_\rho$ is legitimate in the adaptive lower bound of \cite{CCGM26}. This uses its sum rule and concentration estimates for the original, unconstrained, log-concave interpolation; no log-concavity of a spherical shell is assumed. Fix $\rho>0$ and set $\rho(t)=t\rho$. In the notation of that paper, choose
\begin{align}
 \beta^2\dot r(t)&=\E\langle S_{12}\rangle_t,
 \quad\quad\beta\dot\delta(t)=\E\langle S_{12}-S_{11}\rangle_t,\quad\quad
 \dot h(t)=\E\langle H_1\rangle_t,\\
 (\dot q(t),\dot m(t))
 &=\operatorname*{argmax}_{(q,m)\in\widehat D_\rho}
 \left\{\alpha\Psi_{\beta u}(\rho,q,m)
        -\tfrac12\beta^2\dot r(t)(\rho-q)-\beta\lambda\dot h(t)m\right\}.
 \label{eq:enlarged-lower-ODE}
\end{align}
All scalar paths start at zero. Compactness and the preceding concavity give the same continuous maximizing selection as in the original proof (with $m$ omitted if $\lambda=0$). The new range ensures
\begin{align}
 0\le q(t)\le t\rho,
 \qquad |m(t)|\le t\sqrt\rho,
 \qquad 0\le\rho(t)-q(t)\le\rho.
\end{align}
These are precisely the positivity constraints needed for the Gaussian variances in the interpolation. Pr\'ekopa's inequality~{\cite{Prekopa73}} still gives $\dot\delta\ge0$, and the unchanged Cauchy--Schwarz and curvature estimates give
\begin{align}
 r(t)&\ge0,
 &0\le\delta(1)&\le\alpha C,
 &h(1)^2&\le\alpha r(1).
\end{align}

The only adjustment in the global growth estimate is worth making explicit. In part (ii) of the linear-growth proposition in the appendix of \cite{CCGM26}, the condition $\rho(t)-q(t)\le\kappa^{-1}$ bounds the coefficient $t_\xi^2\E\langle\|\xi\|^2/N\rangle_t$. For the present fixed $\rho$ one instead uses $t_\xi^2\le\rho$, obtaining
\begin{align}
 \E\langle Q_{11}\rangle_t
 +|\E\langle S_{11}\rangle_t|
 +\E\langle S_{12}\rangle_t
 \le C_\rho\,[1+h(t)^2+r(t)] .
 \label{eq:rho-dependent-growth}
\end{align}
The bound for $Q_{11}$ itself requires no cutoff on $\rho(t)-q(t)$. The same replacement in the moment estimates gives finite second-moment bounds on every fixed compact range of path parameters. Thus the original continuation argument and Gronwall's inequality give a global solution to \eqref{eq:enlarged-lower-ODE}. On $0<\rho\le K$ the constants can be chosen in terms of $K$. The Gibbs measure used here remains strongly log-concave because $\kappa+\delta(t)\ge\kappa$; the concentration proof for $Q_{ab}$ and $M_1$ consequently applies on these same compact parameter ranges.

For clarity, the sum-rule remainder vanishes because the adaptive choices center the $S$ and $H$ factors. For example,
\begin{align}
 \E\langle(\rho-Q_{11})
       (\E\langle S_{11}\rangle_t-S_{11})\rangle_t
 =\E\langle(\E\langle Q_{11}\rangle_t-Q_{11})
       (\E\langle S_{11}\rangle_t-S_{11})\rangle_t,
\end{align}
and Cauchy--Schwarz uses concentration of $Q_{11}$ and the bounded second moment of $S_{11}$. The $Q_{12},S_{12}$ and $M_1,H_1$ terms are identical in form. This reasoning never requires $\dot q\ge\rho-(\beta\kappa)^{-1}$.

Jensen's inequality for the jointly concave pattern functional, followed by the maximizing choice, now gives
\begin{align}
 p_N
 &\ge\Lambda_\phi(r(1),\delta(1),h(1))
       +\tfrac12\beta\delta(1)\rho\\
 &\quad+\int_0^1\sup_{(q,m)\in\widehat D_\rho}
 \left\{\alpha\Psi_{\beta u}(\rho,q,m)
        -\tfrac12\beta^2\dot r(t)(\rho-q)-\beta\lambda\dot h(t)m\right\}dt
       +o_N(1)\\
 &\ge\inf_{r\ge0}\inf_{(\delta,h)\in T_r}
        \sup_{(q,m)\in\widehat D_\rho}\Phi_u(\rho,q,m,r,\delta,h)+o_N(1)\\
 &=\inf_{r\ge0}\widehat\Phi_u^\star(\rho,r)+o_N(1).
 \label{eq:enlarged-lower}
\end{align}
In the second inequality, the integral of a supremum bounds the supremum with the integrated coefficients. The last equality is Sion's minimax theorem \cite{Sion1958}: both inner domains are compact and convex, $\Phi_u$ is concave in $(q,m)$ by \eqref{eq:scalar-concavity-proof}, and convex in $(\delta,h)$ as a logarithmic moment-generating function plus affine terms. Take $\liminf_N$, then the supremum over $\rho$.

\paragraph{Stationarity and the narrower overlap interval.}
At a solution of all equations (2.17) of \cite{CCGM26}, the $\delta$ equation gives $\rho=\E\langle x^2\rangle_\phi$, while the $r$ equation gives
\begin{align}
 \rho-q=\frac2{\beta^2}\partial_r\Lambda_\phi
        =\E[\langle x^2\rangle_\phi-\langle x\rangle_\phi^2].
\end{align}
The scalar law has potential curvature at least $\beta\kappa$, since $\delta\ge0$ and $\phi$ is convex. Brascamp--Lieb gives $\rho-q\le(\beta\kappa)^{-1}$. This explains the stationary-point observation in \cite{CCGM26}. Establishing equality of the smaller- and larger-domain minimax values solely from interior stationary equations would require a separate boundary argument. It is not needed here: the exact pressure formula and its lower bound are both stated on $\widehat D_\rho$.

\bibliographystyle{unsrtnat}
\bibliography{references}
\end{document}